\documentclass{article}

\usepackage[preprint]{neurips_2026}

\usepackage[utf8]{inputenc}
\usepackage[T1]{fontenc}
\PassOptionsToPackage{hyphens}{url}
\usepackage{hyperref}
\usepackage{url}
\usepackage{booktabs}
\usepackage{amsfonts}
\usepackage{nicefrac}
\usepackage{microtype}
\usepackage{enumitem}
\usepackage{graphicx}
\usepackage{float}
\usepackage{tabularx}
\usepackage{array}
\usepackage{underscore}
\usepackage[table]{xcolor}

\title{SmartGridBench: MCP-Based Industrial\\Agent Benchmarking for Smart Grid\\Transformer Operations}

\author{%
  Wei Alexander Xin\\
  Columbia University\\
  \texttt{wax1@columbia.edu}
  \And
  Akshat Bhandari\\
  Columbia University\\
  \texttt{ab6174@columbia.edu}
  \AND
  Aaron Fan\\
  Columbia University\\
  \texttt{af3623@columbia.edu}
  \And
  Tanisha Rathod\\
  Columbia University\\
  \texttt{tr2828@columbia.edu}
}

\hypersetup{
  hypertexnames=false,
  pdftitle={SmartGridBench: MCP-Based Industrial Agent Benchmarking for Smart Grid Transformer Operations},
  pdfauthor={Wei Alexander Xin, Akshat Bhandari, Aaron Fan, Tanisha Rathod}
}

\usepackage{fvextra,needspace,longtable}
\newcommand{\TraceInk}[1]{black}
\newcommand{\TraceMark}[1]{\rule{1pt}{5pt}}
\newcommand{\TraceLabel}[2]{\TraceMark{#1}\hspace{.4em}\textsf{\textbf{#2}}}
\newcommand{\TraceField}[3]{\Needspace{2\baselineskip}\par{\footnotesize\TraceLabel{#1}{#2}}\par\nopagebreak\VerbatimInput{#3}}
\newcommand{\subhead}[1]{\Needspace{6\baselineskip}\par\smallskip{\large\bfseries #1}\par\nopagebreak}
\newcommand{\loc}[1]{{\scriptsize\linespread{0.92}\selectfont\raggedright\ttfamily #1\par}}
\providecommand{\AppendixLegend}{}
\input{trajectory-design-final}\renewcommand{\AppendixLegend}{\TraceLegend}

\begin{document}
\raggedbottom

\maketitle

\begin{abstract}
Industrial LLM agents are increasingly evaluated as tool-using systems, but
current benchmarks underrepresent maintenance workflows where decisions require
coordinated reasoning across diverse operational interfaces. We present
SmartGridBench, an AssetOpsBench extension for smart-grid power transformer
operations. SmartGridBench pairs a license-clean synthetic transformer fleet
with 36 validated transformer-maintenance scenarios and four tool domains: IoT
telemetry, fault and maintenance standards, time-series forecasting, and work
orders, exposed through both direct-call and Model Context Protocol (MCP) tool
surfaces. The benchmark separates two often-confounded factors in industrial-agent evaluation:
protocol transport overhead and orchestration strategy. In controlled A100 runs
with Llama-3.1-8B-Instruct, we evaluate direct Agent-as-Tool, MCP
Agent-as-Tool, optimized MCP transport, Plan-Execute, Verified Plan-Execute,
Self-Ask, optimized-serving follow-ons, and mitigation ablations over repeated
judged trials. The current evidence floor contains 2,420 judged trajectories
across 37 row groups, including a 31-scenario core matrix and hosted-70B
top-ups. The resulting matrix shows that MCP standardization adds measurable
latency without a corresponding quality gain, that PE-family orchestration
raises judged quality at higher latency, and that Self-Ask and optimized
transport are not uniformly positive. A mitigation ladder over evidence guard,
repair, and fault-risk adjudication makes failure accounting more auditable:
repair is the narrowest positive intervention, while guard and adjudication
often expose quality-completion trade-offs rather than improving pass rate.
SmartGridBench contributes a reusable industrial benchmark resource and an
auditable systems study of protocol and orchestration choices in tool-using
agents.
\end{abstract}

\section{Introduction}

Industrial-agent benchmarks still underrepresent Smart Grid transformer
diagnostics and maintenance workflows, even though transformer operations are
a natural fit for multi-tool agents. A credible maintenance answer may need to
retrieve telemetry, interpret dissolved-gas-analysis (DGA) evidence, forecast
degradation, and create or prioritize a work order. These tasks also expose a
systems question that many agent evaluations blur: is a result caused by the
tool protocol, by the orchestration strategy, by the model, or by failures in
evidence accounting?

SmartGridBench addresses this gap by extending AssetOpsBench~\citep{assetopsbench}
with a Smart Grid transformer-maintenance lane and by treating protocol,
orchestration, and evidence accounting as benchmark variables. The benchmark is
not designed as a model leaderboard. It is an evaluation resource for studying
how tool-using industrial agents behave when the tool surface, artifact schema,
and judged outputs are kept auditable across cells.

This distinction matters because enterprise deployment practice and benchmark
performance do not necessarily reward the same design. Agent-as-Tool (AaT) often
looks strong because iterative tool use creates an implicit reflection loop.
Plan-Execute (PE) remains attractive in settings that value inspectable plans and
handoff structure. Model Context Protocol (MCP) standardization~\citep{mcp} is useful for tool interoperability, but
it can also introduce measurable runtime overhead. We therefore separate
transport from orchestration and reserve reasoning enhancements such as
Self-Ask and verification for explicit follow-on rows rather than silently
moving the baseline.

\paragraph{Contributions.}
SmartGridBench contributes:
\begin{enumerate}[leftmargin=0.7cm,itemsep=0.15em,topsep=0.25em,parsep=0pt,partopsep=0pt]
  \item a Smart Grid transformer-maintenance extension to AssetOpsBench with
  MCP-backed IoT, Failure Mode Sensor Relation (FMSR), Time-Series Foundation
  Model (TSFM), and Work Order (WO) tool~domains;
  \item a validated 36-scenario corpus over a public-safe synthetic transformer
  fleet;
  \item a two-axis evaluation design separating transport overhead from
  orchestration behavior; and
  \item an evidence-backed failure-taxonomy and mitigation analysis for
  tool-using industrial agents.
\end{enumerate}

\section{Benchmark Extension}

\begin{figure}[H]
\centering
\includegraphics[width=\linewidth]{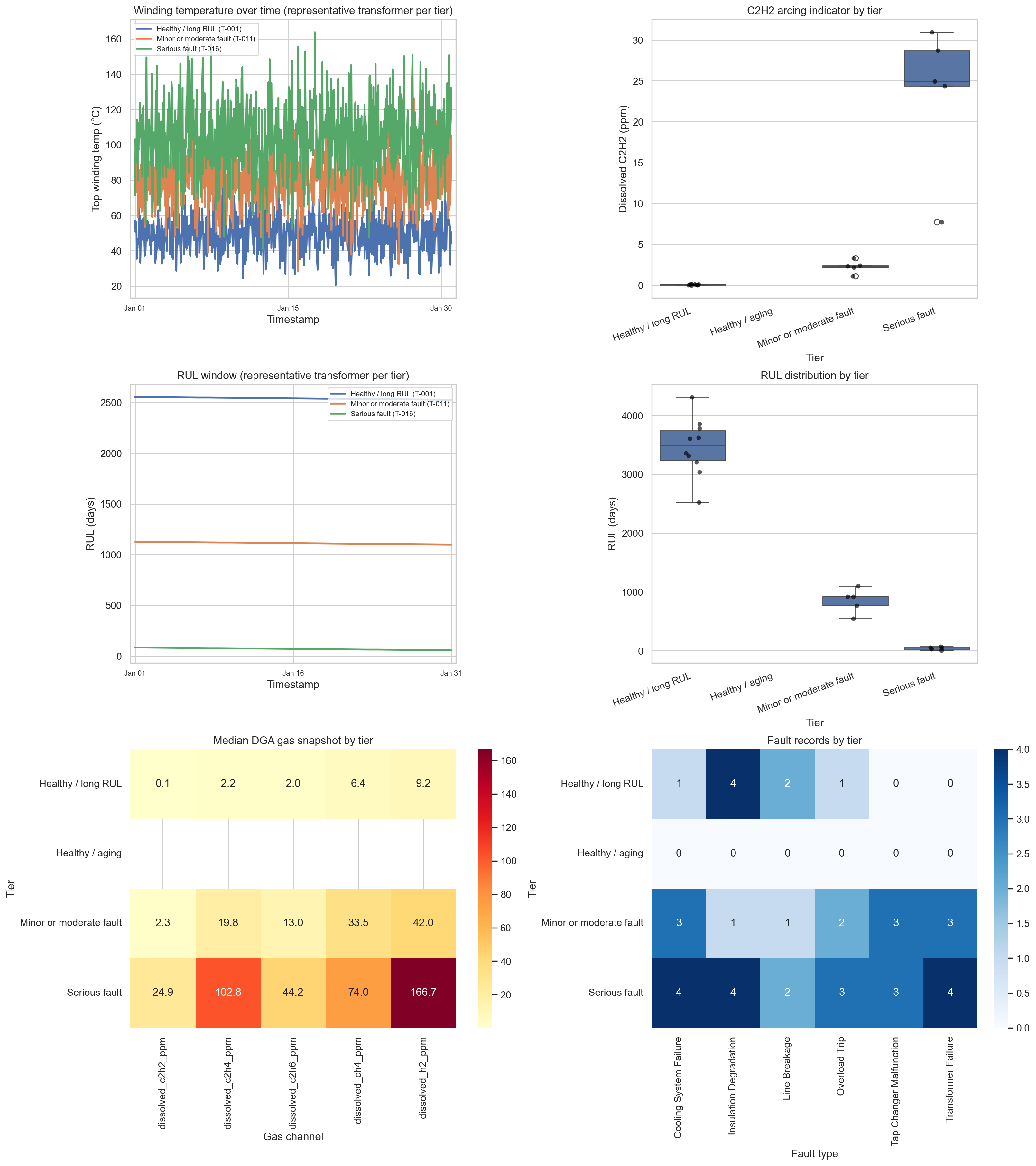}
\caption{Dataset and asset overview used to build the public-safe synthetic
transformer fleet. Source: \texttt{results/figures/notebook01\_dataset\_overview.png}.}
\label{fig:dataset-overview}
\end{figure}

The benchmark extension is built from public transformer-related data
sources~\citep{katser2021,bantipatelDGA,easonlaiHealth,sreshtaMonitoring,ziyaFaults}
reconciled onto a shared synthetic \texttt{transformer\_id} key
(Figure~\ref{fig:dataset-overview}). This lets the four tool domains
(Table~\ref{tab:tool-domains}) operate over the same asset within one
trajectory: an agent can inspect telemetry, diagnose fault evidence, estimate
degradation risk, and recommend maintenance actions for a single transformer
rather than solving isolated one-tool subtasks.

\begin{table}[H]
\centering
\caption{SmartGridBench tool domains. The four-domain shape mirrors
AssetOpsBench while changing the asset class to transformer operations.}
\label{tab:tool-domains}
\begin{tabularx}{\linewidth}{lX}
\toprule
Domain & Role in a Smart Grid maintenance trajectory \\
\midrule
IoT & Retrieve transformer telemetry, operating context, and asset metadata. \\
FMSR & Interpret dissolved-gas-analysis and failure-mode evidence. \\
TSFM & Forecast degradation signals and anomaly trajectories. \\
WO & Create, retrieve, and prioritize maintenance work orders. \\
\bottomrule
\end{tabularx}
\end{table}

Scenario construction follows a realism-first rule: every task names a
transformer, preserves cross-tool consistency through the shared asset key, and
stays inside documented operational bounds for DGA interpretation, loading,
urgency, and work-order fields. The canonical corpus contains 36
validated scenario files and five negative schema fixtures. Thirty-one
scenarios are hand-authored; five generated candidates were promoted only after
manual disposition, bounded edits, and structural validation; the same final
disposition pass rejected 10 of 15 generated candidates as near-duplicates.
This keeps the generation story conservative: generated scenarios extend the
corpus, but they do not replace domain review.

Individual scenario fixture values are checked against IEC/IEEE-style
operational ranges~\citep{iec60599,ieeec57104,duval2001}. Scenario realism,
generated-scenario circularity, and failure accounting are treated as
first-class benchmark artifacts rather than post-hoc notes (see
Section~\ref{sec:limitations} for DGA distributional~scope).

\section{System Design}

The system keeps one benchmark-facing artifact contract across conditions
(Figure~\ref{fig:artifact-contract}).
\texttt{scripts/run\_experiment.sh} writes cell-level \texttt{config.json} and
\texttt{summary.json} plus run-scoped raw artifacts under
\texttt{benchmarks/cell\_<X>/raw/<run-id>/}. Each trial stores raw trajectories,
latencies, judge records, run metadata, and analysis-ready CSV exports. This
shared layout lets transport and orchestration experiments reuse the same
analysis surfaces, Weights \& Biases joins, and profiling references instead
of inventing per-method logging formats.

\begin{figure}[H]
\centering
\fbox{\begin{minipage}{0.92\linewidth}
\centering
\vspace{0.2cm}
\textbf{Scenario query}
$\rightarrow$ \textbf{Benchmark runner}
$\rightarrow$ \textbf{A/B/C/Y/Z execution}\\[0.2cm]
$\rightarrow$ \textbf{Direct tools or MCP servers}
$\rightarrow$ \textbf{summary.json + latencies.jsonl + raw traces}\\[0.2cm]
$\rightarrow$ \textbf{judge outputs + metrics CSVs + failure taxonomy}
\vspace{0.2cm}
\end{minipage}}
\caption{Shared artifact contract across transport and orchestration cells.}
\label{fig:artifact-contract}
\end{figure}

The runtime stack intentionally separates benchmark plumbing from
orchestration logic. Plan-Execute, PE + Self-Ask, Verified PE, and
mitigation variants all write into the same artifact layout, while the
Agent-as-Tool lane uses a shared runner for direct Python tools and MCP
servers. This split keeps logging and reproducibility stable even as
orchestration implementations evolve.

\section{Experimental Design}

Experiment 1 varies transport while holding the orchestration style fixed at
Agent-as-Tool (Table~\ref{tab:experiment-cells}): Cell A uses direct Python tools, Cell B uses MCP baseline
servers, and Cell C uses optimized MCP transport. Cell D is an additional
optimized-serving follow-on. Experiment 2 varies orchestration while holding
the tool protocol fixed at MCP: Cell B is the Agent-as-Tool anchor, Cell Y is
Plan-Execute, and Cell Z is Verified Plan-Execute. PE + Self-Ask and Verified
PE + Self-Ask are treated as follow-on rows rather than replacements for the
baselines.

\begin{table}[H]
\centering
\caption{Core experimental cells. B is the shared anchor: MCP transport
baseline in Experiment 1 and Agent-as-Tool orchestration baseline in
Experiment 2.}
\label{tab:experiment-cells}
\begin{tabularx}{\linewidth}{lllX}
\toprule
Cell & Display & Axis & Meaning \\
\midrule
A & AT-I & Transport & Agent-as-Tool with direct in-process tools. \\
B & AT-M & Shared anchor & Agent-as-Tool with MCP baseline servers. \\
C & AT-TP & Transport & Agent-as-Tool with optimized MCP transport. \\
D & AT-TPQ & Follow-on & Optimized MCP plus optimized serving stack. \\
Y & PE-M & Orchestration & Plan-Execute with MCP baseline servers. \\
Z & V-M & Orchestration & Verified Plan-Execute with MCP baseline servers. \\
YS & PE-S-M & Follow-on & Plan-Execute + Self-Ask. \\
ZS & V-S-M & Follow-on & Verified Plan-Execute + Self-Ask. \\
\bottomrule
\end{tabularx}
\end{table}

The evidence floor is intentionally tiered. The broad quality table uses the
31-scenario core matrix with five trials per scenario per cell. Latency claims
use a tighter six-scenario final A100 cohort where all compared rows have
matched latency artifacts. Hosted-70B rows are reported as top-ups and must be
read with their own per-cell sample sizes: A/B/C use 45 judged trials each,
while Y/YS/Z/ZS use 75 judged trials each. We do not mix these rows into the
main 8B table without disclosing sample~size.

All paper tables are gated by
\texttt{results/metrics/evidence\_registry.csv}, which selects 2,420
paper-grade judged trajectories (\texttt{include\_in\_paper=true}) from a
larger 3,716-row evaluation pool while preserving superseded, diagnostic, and
invalid-tooling rows for auditability.

For the 155 plain Plan-Execute trials in the 31-scenario core matrix
(Cell Y), the SmartGridBench runner called the AssetOpsBench planner and
executor with Self-Ask disabled.

\section{Results}

\subsection{Core 31-scenario quality matrix}

\begin{table}[H]
\centering
\caption{Post-freeze 31-scenario core matrix. Each row is 31 scenarios times 5
trials. Llama-3.1-8B-Instruct~\citep{llama3} was the actor, and
Llama-4-Maverick-17B-128E-Instruct (FP8, served via watsonx) scored the
completed trajectories.\newline
Source: \texttt{results/metrics/gcp\_post175\_core31\_summary.csv}.}
\label{tab:core31-quality}
\begin{tabular}{llrrr}
\toprule
Cell & Meaning & Judged trials & Judge mean & Judge pass \\
\midrule
A & Agent-as-Tool direct & 155 & 0.474 & 67/155 (43.2\%) \\
B & Agent-as-Tool MCP & 155 & 0.442 & 57/155 (36.8\%) \\
C & Agent-as-Tool optimized MCP & 155 & 0.473 & 61/155 (39.4\%) \\
Y & Plan-Execute MCP & 155 & 0.582 & 76/155 (49.0\%) \\
YS & Plan-Execute + Self-Ask & 155 & 0.606 & 78/155 (50.3\%) \\
Z & Verified Plan-Execute & 155 & 0.599 & 86/155 (55.5\%) \\
ZS & Verified PE + Self-Ask & 155 & 0.620 & 80/155 (51.6\%) \\
\bottomrule
\end{tabular}
\end{table}

\begin{figure}[H]
\centering
\includegraphics[width=0.88\linewidth]{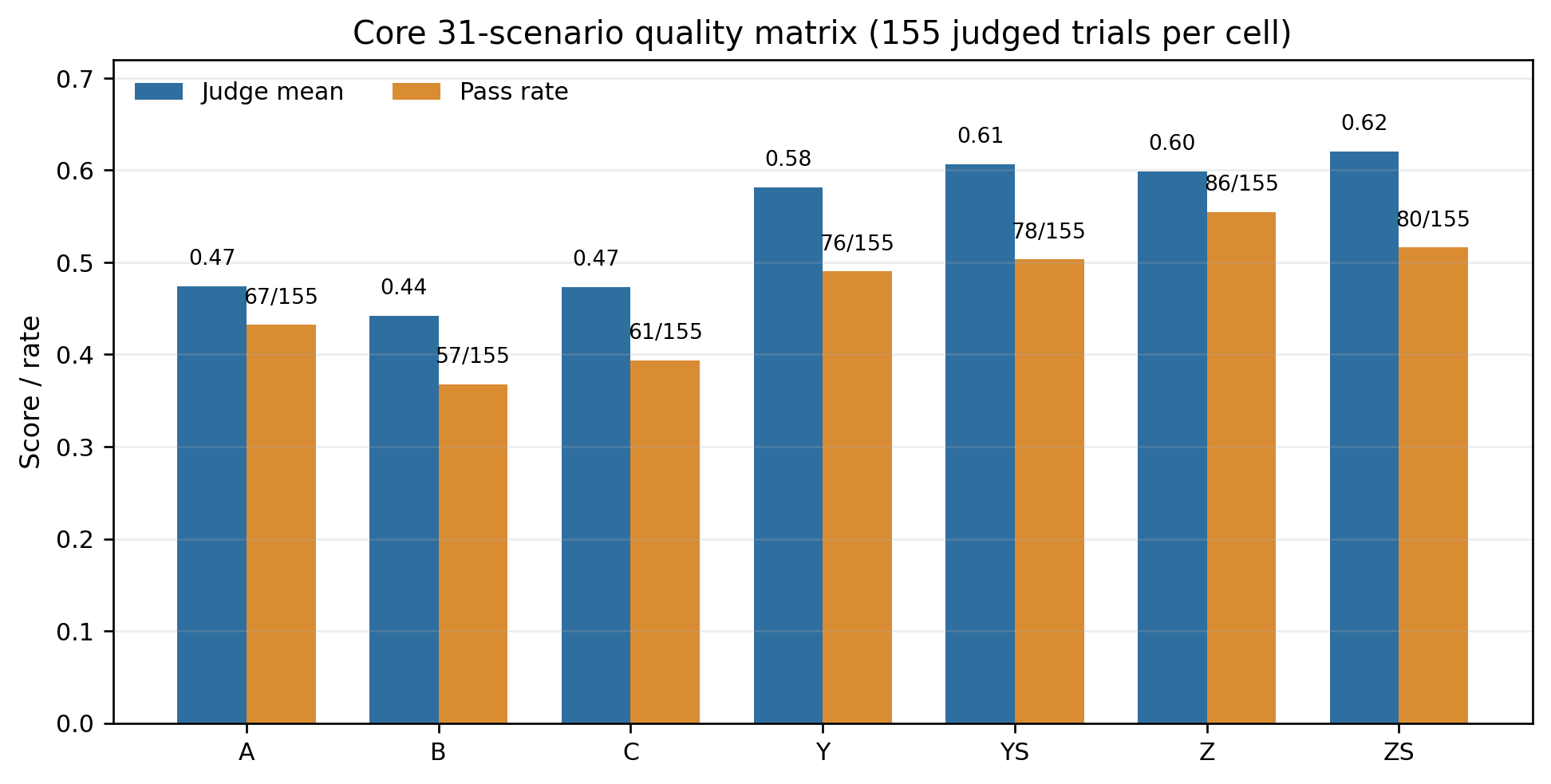}
\caption{Judge mean and pass rate across the core 31-scenario matrix. The
figure highlights that PE-family rows improve judged quality relative to the
Agent-as-Tool rows, while Self-Ask is not uniformly positive.}
\label{fig:core31-quality}
\end{figure}

The broad matrix (Table~\ref{tab:core31-quality}, Figure~\ref{fig:core31-quality}) supports two main findings. First, MCP standardization does
not improve judged quality relative to direct Agent-as-Tool: Cell B (AT-M) is below
Cell A (AT-I) on both mean score and pass rate, while optimized MCP (Cell C) recovers mean score
but not pass rate. Second, PE-family orchestration improves judged quality
relative to the AaT rows. The strongest pass-rate row is Verified
Plan-Execute, while the strongest mean-score row is Verified PE + Self-Ask.
Self-Ask is therefore a useful ablation but not a uniformly positive lever:
it improves Plan-Execute slightly, but lowers the Verified PE pass rate.

\subsection{Latency and optimized transport}

\begin{table}[H]
\centering
\caption{Matched final-six A100 latency cohort. Each row is six scenarios
times five trials. Source:
\texttt{results/metrics/gcp\_a100\_final\_matrix\_summary.csv}.}
\label{tab:latency-results}
\begin{tabular}{llrrrr}
\toprule
Cell & Meaning & N & p50 latency & p95 latency & Judge pass \\
\midrule
AT-I & Direct tools & 30 & 8.51s & 20.73s & 6/30 \\
AT-M & MCP baseline & 30 & 12.22s & 13.99s & 3/30 \\
AT-TP & Optimized MCP & 30 & 12.01s & 14.58s & 6/30 \\
AT-TPQ & Optimized MCP + serving & 30 & 11.38s & 12.87s & 3/30 \\
PE-M & Plan-Execute MCP & 30 & 29.62s & 60.74s & 17/30 \\
V-M & Verified Plan-Execute & 30 & 37.92s & 94.93s & 22/30 \\
PE-S-TP & PE + Self-Ask + opt. MCP & 30 & 20.26s & 41.70s & 17/30 \\
V-S-TP & Verified PE + Self-Ask + opt. MCP & 30 & 27.30s & 75.22s & 16/30 \\
\bottomrule
\end{tabular}
\end{table}

\begin{figure}[H]
\centering
\includegraphics[width=0.90\linewidth]{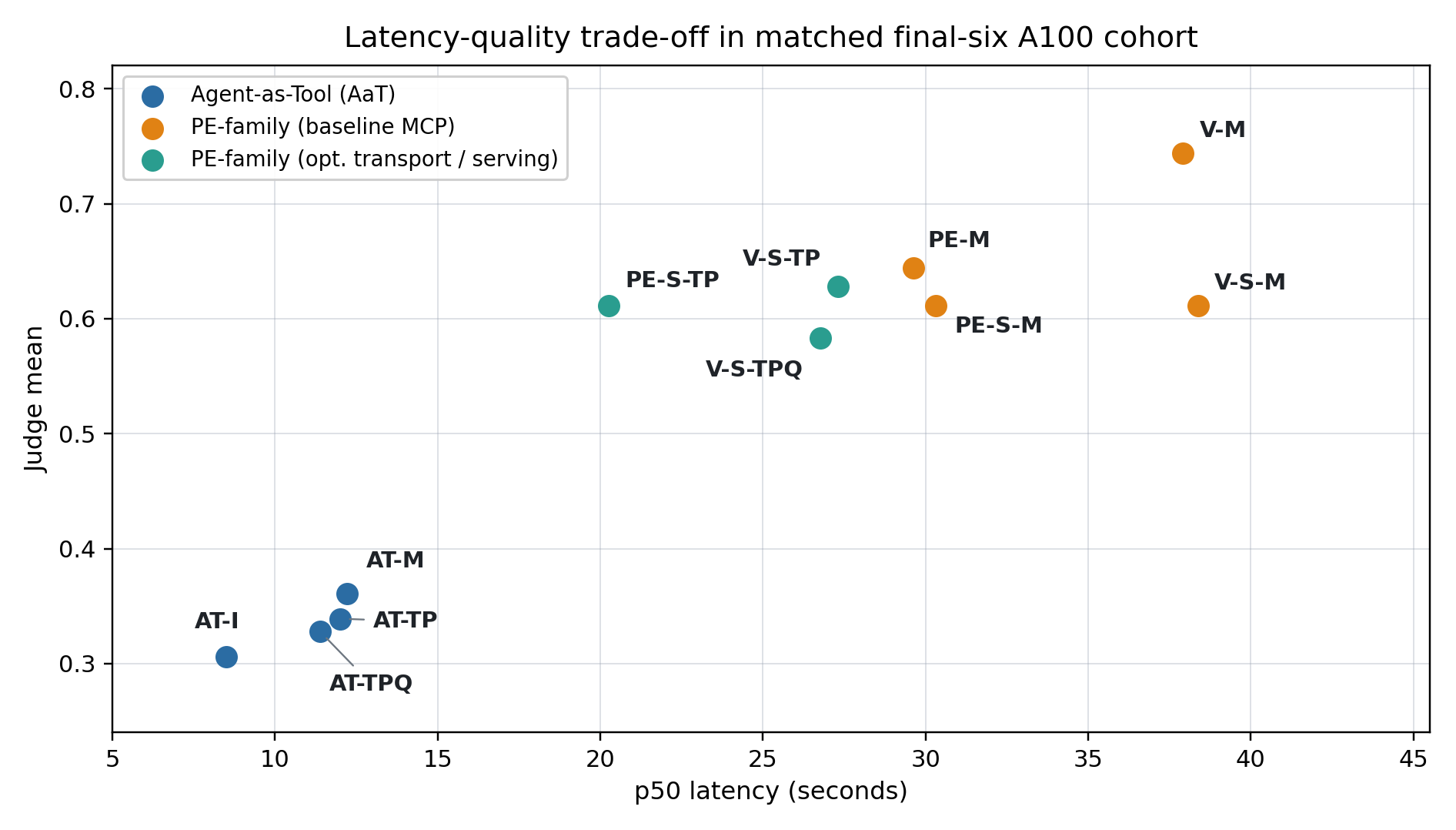}
\caption{Latency-quality trade-off in the matched final-six A100 cohort
(\texttt{results/metrics/gcp\_a100\_final\_matrix\_summary.csv}). Plotted points
cover all eight Table~\ref{tab:latency-results} rows plus three matched rows:
baseline-MCP Self-Ask rows PE-S-M and V-S-M (Table~\ref{tab:experiment-cells})
and V-S-TPQ (Verified PE + Self-Ask with optimized MCP and optimized serving).
MCP adds p50 latency relative to direct tools; optimized transport improves some
latency rows without reliably improving judged~quality.}
\label{fig:latency-tradeoff}
\end{figure}

The latency result (Table~\ref{tab:latency-results}, Figure~\ref{fig:latency-tradeoff}) is also not a simple win story. In the AaT lane, MCP adds
single-digit-second p50 overhead relative to direct tools, and optimized MCP
transport only slightly reduces that p50 in the matched final-six cohort. The
optimized serving stack reduces p95 latency in AaT but still does not improve
quality. In the PE-family follow-ons, optimized transport reduces latency
substantially relative to the matched PE-family baselines, but this should be
read as a systems efficiency result rather than an answer-quality result.

\subsection{Hosted-70B top-ups}

Hosted-70B rows (Llama-3.3-70B-Instruct, model ID
\texttt{meta-llama/llama-3-3-70b-instruct}, served via watsonx) provide a
model-size sanity check rather than a direct replacement for the 8B matrix. Across the post-freeze top-ups, the AaT 70B rows
use 45 judged trials per cell and the PE-family 70B rows use 75 judged trials
per cell. The strongest hosted-70B mean score is Verified PE + Self-Ask
(0.644, 39/75 pass), but the gains are modest relative to the 8B PE-family
matrix. We therefore keep 70B as corroborating evidence: larger model calls do
not erase the need for grounded tool use and failure accounting.

\section{Failure Analysis and Mitigation}

Execution cleanliness is not enough for an industrial-agent benchmark. A run
that completes without crashing can still be semantically wrong, internally
contradictory, or overconfident relative to its own evidence. SmartGridBench
therefore records judge scores, failure dimensions, and trajectory-backed
failure classifications alongside latency.

\begin{figure}[H]
\centering
\includegraphics[width=0.86\linewidth]{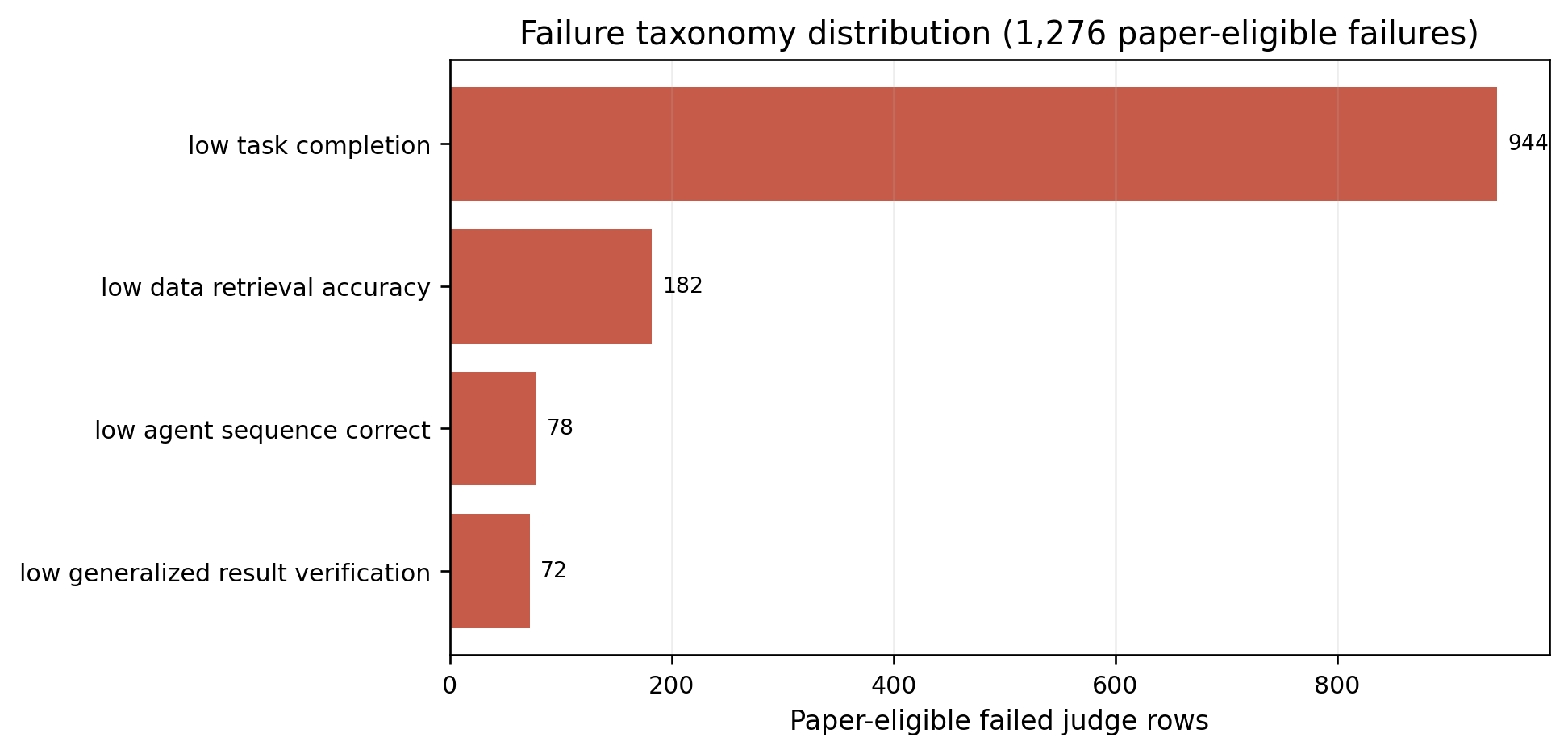}
\caption{Auto-taxonomy distribution over 1,276 paper-eligible failed judge
rows. Source: \texttt{results/metrics/failure\_taxonomy\_current.csv}.}
\label{fig:failure-taxonomy}
\end{figure}

The current failure-taxonomy export contains 1,276 paper-eligible failed
judge rows (Figure~\ref{fig:failure-taxonomy}). To calibrate paper examples, we audited a 46-row
(\texttt{experiment\_cell}, \texttt{auto\_taxonomy\_label}) stratified sample
against the underlying judge logs and trajectories. This sample is coverage
over failure strata rather than a prevalence estimate over all failures. The
manual sample confirmed 42 rows, suggested one relabel, and marked three rows
as evidence-thin. Among audited rows with a concrete Multi-Agent System Failure
Taxonomy (MAST) label~\citep{cemri2025mast}, 34 map to task verification and 9
map to inter-agent orchestration; no specification failures appeared in the
sample. Recurring patterns include wrong sensor names followed by overconfident
outage recommendations, physically incompatible DGA/failure-mode matches,
work-order creation without preceding diagnostic evidence, and
optimized-serving tool calls with invented failure-mode~IDs.

\begin{table}[H]
\centering
\caption{Mitigation ladder over the 15-scenario post-freeze cohort. Each row
has 75 judged trials. Source:
\texttt{results/metrics/mitigation\_before\_after.csv}, rendered from
\texttt{results/metrics/gcp\_post175\_mitigation\_4tier\_summary.csv}.}
\label{tab:mitigation-results}
\begin{tabular}{llrrr}
\toprule
Lane & Rung & Judge mean & Judge pass & Delta vs. baseline \\
\midrule
YS & baseline & 0.611 & 40/75 & -- \\
YS & evidence guard & 0.476 & 36/75 & $-$4 pass \\
YS & repair & 0.580 & 36/75 & $-$4 pass \\
YS & adjudication & 0.524 & 31/75 & $-$9 pass \\
ZS & baseline & 0.569 & 36/75 & -- \\
ZS & evidence guard & 0.509 & 35/75 & $-$1 pass \\
ZS & repair & 0.578 & 37/75 & $+$1 pass \\
ZS & adjudication & 0.524 & 31/75 & $-$5 pass \\
\bottomrule
\end{tabular}
\end{table}

\begin{figure}[H]
\centering
\includegraphics[width=0.86\linewidth]{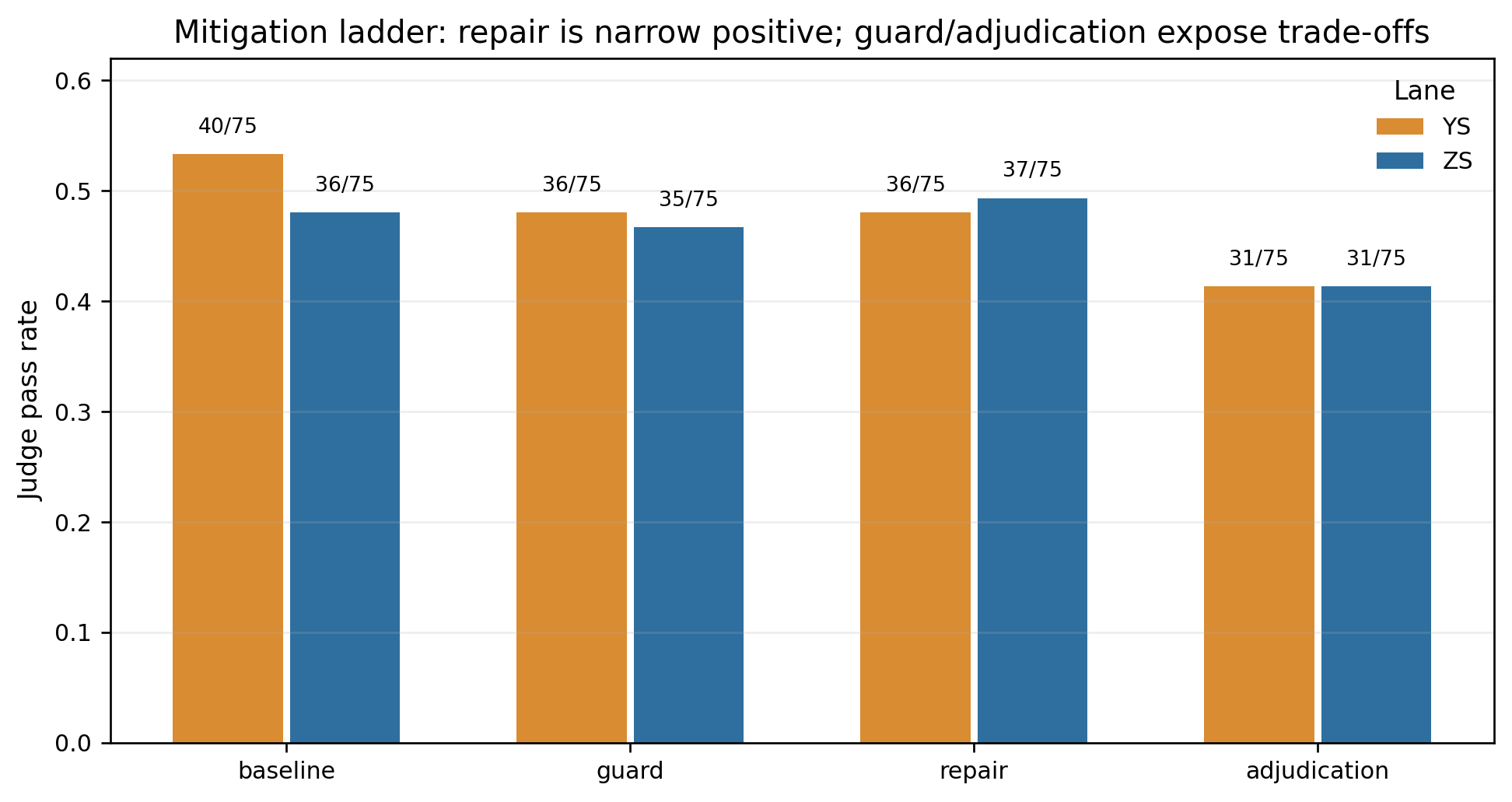}
\caption{Mitigation ladder pass rates. Repair is the only rung with a
positive pass-rate delta, and only narrowly in the verified Self-Ask lane.}
\label{fig:mitigation-ladder}
\end{figure}

The mitigation ladder (Table~\ref{tab:mitigation-results}, Figure~\ref{fig:mitigation-ladder}) is scientifically useful because it prevents an overly
simple universal-lift story. Detection guardrails and
adjudication often make the agent more conservative or expose unresolved
evidence conflicts, which can lower pass rate under the current rubric. Repair
is the clearest positive intervention, but only narrowly in the verified lane.
This is exactly the kind of result an evaluations paper should surface: a
benchmark must distinguish error detection, error repair, final-answer quality,
and operational completion.

\section{Limitations}
\label{sec:limitations}

SmartGridBench is a targeted benchmark resource, not a production grid-control
system. The transformer fleet is synthetic and public-safe. Its scenario
fixtures are range-checked and operationally plausible, but a separate
statistical realism validator finds that the small synthetic DGA distribution
does not yet match a real labeled DGA reference
distribution~\citep{bantipatelDGA,ariasMejia2020}. We therefore claim plausible
fixture values and auditable scenario construction rather than real-fleet
distributional fidelity.

The evaluation is also model- and infrastructure-specific. Most reported rows
use Llama-3.1-8B-Instruct on A100 infrastructure; hosted-70B rows use smaller
sample sizes and serve only as top-ups. LLM-as-judge
scores are useful for repeated evaluation, but they are not a substitute for
full expert review. We mitigate this by preserving judge logs, raw
trajectories, manual audit examples, and failure-taxonomy outputs so readers
can inspect the basis for the claims. We also report repeated-trial counts,
means, and pass counts rather than confidence intervals or formal significance
tests; statistical uncertainty estimates are a natural next step as the
benchmark stabilizes.

Finally, generated-scenario circularity is a real risk. An LLM can produce
domain-shaped text that passes schema validation while still being redundant
or operationally weak. SmartGridBench handles generated scenarios through
staged disposition and bounded promotion, but a larger expert review pass
remains future work.

\section{Broader Impact}

Reliable transformer maintenance can reduce outage risk and make industrial AI
systems easier to audit before deployment. The negative side is also clear:
over-trusting a tool-using agent in maintenance operations could accelerate a
wrong outage recommendation or hide missing evidence behind fluent language.
SmartGridBench is therefore released as an evaluation and auditing resource,
not as an operational decision system, and the paper emphasizes failure modes
and evidence traces rather than deployment claims.

\section{Reproducibility and Release}

{\raggedright
The public repository is at
\url{https://github.com/HPML6998-S26-Team13/hpml-assetopsbench-smart-grid-mcp},
and the hosted artifact (snapshot
\texttt{d606d10765e1ec97e97e3683f6a3794ecf64bb17}) is at
\url{https://huggingface.co/datasets/garn-garn/smartgridbench-review-artifact}
(code at \href{https://huggingface.co/datasets/garn-garn/smartgridbench-review-artifact/tree/main/code}{\texttt{/tree/main/code}},
Croissant metadata at \href{https://huggingface.co/datasets/garn-garn/smartgridbench-review-artifact/resolve/main/croissant.json}{\texttt{/resolve/main/croissant.json}}).\par}

The artifact includes the scenario catalog, canonical JSON scenarios, negative
schema fixtures, paper-grade evidence tables, compact judge scores, manual
judge-audit material, an executable code package, file manifest, provenance and
validation notes, and CC BY 4.0 (artifact) / MIT (code) licenses. The
repository-level contract preserves run IDs, raw trajectories, judge logs,
metrics CSVs, and hardware provenance to trace table rows back to
concrete~executions.

\section{Conclusion}

SmartGridBench extends AssetOpsBench into Smart Grid transformer maintenance
and uses that extension to study protocol, orchestration, and evidence
accounting as benchmark variables. The current evidence supports a practical
lesson: MCP standardization is useful, but its overhead is measurable and
transport optimization alone does not make an industrial agent reliable. The stronger
benchmark signal comes from combining systems measurements with judged
quality, manual audit examples, and failure taxonomy so readers can see not
only whether an agent ran, but whether it ran fast, grounded its answer, and
left enough evidence for a maintainer to trust it.

\section*{Acknowledgments}

We thank Dr. Dhaval Patel and Shuxin Lin of IBM Research for mentoring our team and for their guidance on AssetOpsBench and industrial agent evaluation \& benchmarking.

{\small
\setlength{\bibsep}{0pt}
\bibliographystyle{plainnat}
\bibliography{references}
}

\clearpage
\newgeometry{top=.68in,bottom=.70in,left=.78in,right=.78in}
\raggedbottom\raggedright
\setlength{\parindent}{0pt}\setlength{\parskip}{0pt}
\fontsize{9}{10.3}\selectfont
\fvset{fontsize=\fontsize{7}{7.6}\selectfont,baselinestretch=.96,xleftmargin=9pt,breaklines=true,breakanywhere=true,breaksymbolleft={},breaksymbolright={},breakautoindent=false,breakindent=4pt,tabsize=4,listparameters={\setlength{\topsep}{0pt}\setlength{\partopsep}{0pt}\setlength{\parsep}{0pt}}}
\section*{A. Six examples from the run records}
\vspace{-2pt}The first trajectory is complete. The other examples show the decisive steps from a passing Plan-Execute trial, a matched guard and repair pair, a verifier retry, a hosted-70B trial, and an adjudication decision. A marked omission gives the extent of each cut. Scores and comments are the original judge's. All paths refer to the public Team~13 repository at \href{https://github.com/HPML6998-S26-Team13/hpml-assetopsbench-smart-grid-mcp/tree/63c009eb3dc5427c2ba45abd5842301f30ad6945}{\texttt{63c009e}}.\par\vspace{1.5pt}
{\scriptsize\setlength{\tabcolsep}{2.7pt}\setlength{\aboverulesep}{1.5pt}\setlength{\belowrulesep}{1.5pt}\renewcommand{\arraystretch}{1.02}
\begin{tabularx}{\linewidth}{@{}lllccl>{\raggedright\arraybackslash}p{.13\linewidth}Xl@{}}
\toprule
Example & Cell/model & Scenario/trial & Calls & Errors & Active control & Score and verdict & What it shows & Page \\
\midrule
A1 & A / 8B & SGT-009/3 & 4 & 1 & None & 0.0 fail & Audited AaT failure & \pageref{ex:a1} \\
A2 & Y / 8B & SGT-005/1 & 4 & 0 & None & 1.0 pass & Passing plan & \pageref{ex:a2} \\
A3 & YS / 8B & SGT-007/1 & 6/7 & 1/1 & Block / repair & 0.0 fail / 0.6667 pass & Matched pair & \pageref{ex:a3g} / \pageref{ex:a3r} \\
A4 & Z / 8B & SGT-007/1 & 10 & 2 & Retry, replan & 0.3333 fail & Tool retry & \pageref{ex:a4} \\
A5 & A70B / 70B & SGT-009/3 & 6 & 1 & None & 0.5 fail & Matched hosted trial & \pageref{ex:a5} \\
A6 & YS / 8B & SGT-003/1 & 4 & 0 & Finalize & 0.3333 fail & Evidence decision & \pageref{ex:a6} \\
\bottomrule\end{tabularx}\par}
{\footnotesize A3 gives guard then repair. Tool errors count returned errors; the judge assesses the final answer.\par}
\AppendixLegend
\subhead{A1. Agent-as-Tool · audited failure · complete}\phantomsection\label{ex:a1}
First confirmed AaT failure in audit-file order with a MAST label and a paper-included run. Every call, argument, result and the final assistant turn are shown. JSON values retain their contents; indentation is for display. The first assistant turn contains only its four calls.\par
\loc{Run ID: \mbox{core15x5}\mbox{\_}\allowbreak{}\mbox{post175}\mbox{\_}\allowbreak{}\mbox{a100}\mbox{\_}\allowbreak{}\mbox{cu}\mbox{\_}\allowbreak{}\mbox{20260505T0724Z}\mbox{\_}\allowbreak{}\mbox{A}\mbox{\_}\allowbreak{}\mbox{post175}\mbox{\_}\allowbreak{}\mbox{15x5}\mbox{\_}\allowbreak{}\mbox{aat}\mbox{\_}\allowbreak{}\mbox{direct}}
\loc{\mbox{benchmarks}\mbox{/}\allowbreak{}\mbox{cell}\mbox{\_}\allowbreak{}\mbox{A}\mbox{\_}\allowbreak{}\mbox{direct}\mbox{/}\allowbreak{}\mbox{raw}\mbox{/}\allowbreak{}\mbox{core15x5}\mbox{\_}\allowbreak{}\mbox{post175}\mbox{\_}\allowbreak{}\mbox{a100}\mbox{\_}\allowbreak{}\mbox{cu}\mbox{\_}\allowbreak{}\mbox{20260505T0724Z}\mbox{\_}\allowbreak{}\mbox{A}\mbox{\_}\allowbreak{}\mbox{post175}\mbox{\_}\allowbreak{}\mbox{15x5}\mbox{\_}\allowbreak{}\mbox{aat}\mbox{\_}\allowbreak{}\mbox{direct}\mbox{/}\allowbreak{}\mbox{2026-05-05}\mbox{\_}\allowbreak{}\mbox{A}\mbox{\_}\allowbreak{}\mbox{llama-3-1-8b-instruct}\mbox{\_}\allowbreak{}\mbox{agent}\mbox{\_}\allowbreak{}\mbox{as}\mbox{\_}\allowbreak{}\mbox{tool}\mbox{\_}\allowbreak{}\mbox{direct}\mbox{\_}\allowbreak{}\mbox{multi}\mbox{\_}\allowbreak{}\mbox{01}\mbox{\_}\allowbreak{}\mbox{end}\mbox{\_}\allowbreak{}\mbox{to}\mbox{\_}\allowbreak{}\mbox{end}\mbox{\_}\allowbreak{}\mbox{fault}\mbox{\_}\allowbreak{}\mbox{response}\mbox{\_}\allowbreak{}\mbox{run03.json}}
\loc{\mbox{results}\mbox{/}\allowbreak{}\mbox{judge}\mbox{\_}\allowbreak{}\mbox{logs}\mbox{/}\allowbreak{}\mbox{core15x5}\mbox{\_}\allowbreak{}\mbox{post175}\mbox{\_}\allowbreak{}\mbox{a100}\mbox{\_}\allowbreak{}\mbox{cu}\mbox{\_}\allowbreak{}\mbox{20260505T0724Z}\mbox{\_}\allowbreak{}\mbox{A}\mbox{\_}\allowbreak{}\mbox{post175}\mbox{\_}\allowbreak{}\mbox{15x5}\mbox{\_}\allowbreak{}\mbox{aat}\mbox{\_}\allowbreak{}\mbox{direct}\mbox{/}\allowbreak{}\mbox{SGT-009}\mbox{\_}\allowbreak{}\mbox{run03}\mbox{\_}\allowbreak{}\mbox{judge}\mbox{\_}\allowbreak{}\mbox{log.json}}
\loc{\mbox{data}\mbox{/}\allowbreak{}\mbox{scenarios}\mbox{/}\allowbreak{}\mbox{multi}\mbox{\_}\allowbreak{}\mbox{01}\mbox{\_}\allowbreak{}\mbox{end}\mbox{\_}\allowbreak{}\mbox{to}\mbox{\_}\allowbreak{}\mbox{end}\mbox{\_}\allowbreak{}\mbox{fault}\mbox{\_}\allowbreak{}\mbox{response.json}}
\par\noindent\begin{minipage}{\linewidth}\ifdefined\tcbset\tcbset{breakable/.default=false}\fi\TraceField{scenario}{SGT-009 · trial 3}{listings/001-scenario.txt}\end{minipage}\par
\par\noindent\begin{minipage}{\linewidth}
\TraceField{call}{Call 1}{listings/002-call.txt}
\TraceField{arguments}{Arguments}{listings/003-arguments.txt}
\end{minipage}\par
\par\noindent\begin{minipage}{\linewidth}\ifdefined\tcbset\tcbset{breakable/.default=false}\fi\TraceField{result}{Result}{listings/004-result.txt}\end{minipage}\par
\par\noindent\begin{minipage}{\linewidth}
\TraceField{call}{Call 2}{listings/005-call.txt}
\TraceField{arguments}{Arguments}{listings/006-arguments.txt}
\end{minipage}\par
\par\noindent\begin{minipage}{\linewidth}\ifdefined\tcbset\tcbset{breakable/.default=false}\fi\TraceField{result-error}{Result}{listings/007-result.txt}\end{minipage}\par
\par\noindent\begin{minipage}{\linewidth}
\TraceField{call}{Call 3}{listings/008-call.txt}
\TraceField{arguments}{Arguments}{listings/009-arguments.txt}
\end{minipage}\par
\par\noindent\begin{minipage}{\linewidth}\ifdefined\tcbset\tcbset{breakable/.default=false}\fi\TraceField{result}{Result}{listings/010-result.txt}\end{minipage}\par
\par\noindent\begin{minipage}{\linewidth}
\TraceField{call}{Call 4}{listings/011-call.txt}
\TraceField{arguments}{Arguments}{listings/012-arguments.txt}
\end{minipage}\par
\par\noindent\begin{minipage}{\linewidth}\ifdefined\tcbset\tcbset{breakable/.default=false}\fi\TraceField{result}{Result}{listings/013-result.txt}\end{minipage}\par
\par\noindent\begin{minipage}{\linewidth}\ifdefined\tcbset\tcbset{breakable/.default=false}\fi\TraceField{answer}{Final answer}{listings/014-answer.txt}\end{minipage}\par
\par\noindent\begin{minipage}{\linewidth}\ifdefined\tcbset\tcbset{breakable/.default=false}\fi\TraceField{score-fail}{Judge score}{listings/015-score.txt}\end{minipage}\par
\par\noindent\begin{minipage}{\linewidth}\ifdefined\tcbset\tcbset{breakable/.default=false}\fi\TraceField{rationale}{Judge rationale}{listings/016-rationale.txt}\end{minipage}\par
\par\noindent\begin{minipage}{\linewidth}\ifdefined\tcbset\tcbset{breakable/.default=false}\fi\loc{\mbox{data}\mbox{/}\allowbreak{}\mbox{audit}\mbox{/}\allowbreak{}\mbox{issue194}\mbox{\_}\allowbreak{}\mbox{decisions.tsv}}
\TraceField{audit}{Audited MAST label · failure stage · note}{listings/017-audit.txt}\end{minipage}\par
\subhead{A2. Plain Plan-Execute · passing trial}\phantomsection\label{ex:a2}
In the first paper-included plain Cell Y run in registry order, this is the first pass ordered by scenario ID and trial number.\par
\loc{Run ID: \mbox{core15x5}\mbox{\_}\allowbreak{}\mbox{post175}\mbox{\_}\allowbreak{}\mbox{a100}\mbox{\_}\allowbreak{}\mbox{ixqt}\mbox{\_}\allowbreak{}\mbox{east}\mbox{\_}\allowbreak{}\mbox{20260505T0724Z}\mbox{\_}\allowbreak{}\mbox{Y}\mbox{\_}\allowbreak{}\mbox{post175}\mbox{\_}\allowbreak{}\mbox{15x5}\mbox{\_}\allowbreak{}\mbox{exp2}\mbox{\_}\allowbreak{}\mbox{cell}\mbox{\_}\allowbreak{}\mbox{Y}\mbox{\_}\allowbreak{}\mbox{pe}\mbox{\_}\allowbreak{}\mbox{mcp}\mbox{\_}\allowbreak{}\mbox{baseline}}
\loc{\mbox{benchmarks}\mbox{/}\allowbreak{}\mbox{cell}\mbox{\_}\allowbreak{}\mbox{Y}\mbox{\_}\allowbreak{}\mbox{plan}\mbox{\_}\allowbreak{}\mbox{execute}\mbox{/}\allowbreak{}\mbox{raw}\mbox{/}\allowbreak{}\mbox{core15x5}\mbox{\_}\allowbreak{}\mbox{post175}\mbox{\_}\allowbreak{}\mbox{a100}\mbox{\_}\allowbreak{}\mbox{ixqt}\mbox{\_}\allowbreak{}\mbox{east}\mbox{\_}\allowbreak{}\mbox{20260505T0724Z}\mbox{\_}\allowbreak{}\mbox{Y}\mbox{\_}\allowbreak{}\mbox{post175}\mbox{\_}\allowbreak{}\mbox{15x5}\mbox{\_}\allowbreak{}\mbox{exp2}\mbox{\_}\allowbreak{}\mbox{cell}\mbox{\_}\allowbreak{}\mbox{Y}\mbox{\_}\allowbreak{}\mbox{pe}\mbox{\_}\allowbreak{}\mbox{mcp}\mbox{\_}\allowbreak{}\mbox{baseline}\mbox{/}\allowbreak{}\mbox{2026-05-05}\mbox{\_}\allowbreak{}\mbox{Y}\mbox{\_}\allowbreak{}\mbox{llama-3-1-8b-instruct}\mbox{\_}\allowbreak{}\mbox{plan}\mbox{\_}\allowbreak{}\mbox{execute}\mbox{\_}\allowbreak{}\mbox{baseline}\mbox{\_}\allowbreak{}\mbox{tsfm}\mbox{\_}\allowbreak{}\mbox{01}\mbox{\_}\allowbreak{}\mbox{rul}\mbox{\_}\allowbreak{}\mbox{forecast}\mbox{\_}\allowbreak{}\mbox{maintenance}\mbox{\_}\allowbreak{}\mbox{window}\mbox{\_}\allowbreak{}\mbox{run01.json}}
\loc{\mbox{results}\mbox{/}\allowbreak{}\mbox{judge}\mbox{\_}\allowbreak{}\mbox{logs}\mbox{/}\allowbreak{}\mbox{core15x5}\mbox{\_}\allowbreak{}\mbox{post175}\mbox{\_}\allowbreak{}\mbox{a100}\mbox{\_}\allowbreak{}\mbox{ixqt}\mbox{\_}\allowbreak{}\mbox{east}\mbox{\_}\allowbreak{}\mbox{20260505T0724Z}\mbox{\_}\allowbreak{}\mbox{Y}\mbox{\_}\allowbreak{}\mbox{post175}\mbox{\_}\allowbreak{}\mbox{15x5}\mbox{\_}\allowbreak{}\mbox{exp2}\mbox{\_}\allowbreak{}\mbox{cell}\mbox{\_}\allowbreak{}\mbox{Y}\mbox{\_}\allowbreak{}\mbox{pe}\mbox{\_}\allowbreak{}\mbox{mcp}\mbox{\_}\allowbreak{}\mbox{baseline}\mbox{/}\allowbreak{}\mbox{SGT-005}\mbox{\_}\allowbreak{}\mbox{run01}\mbox{\_}\allowbreak{}\mbox{judge}\mbox{\_}\allowbreak{}\mbox{log.json}}
\loc{\mbox{data}\mbox{/}\allowbreak{}\mbox{scenarios}\mbox{/}\allowbreak{}\mbox{tsfm}\mbox{\_}\allowbreak{}\mbox{01}\mbox{\_}\allowbreak{}\mbox{rul}\mbox{\_}\allowbreak{}\mbox{forecast}\mbox{\_}\allowbreak{}\mbox{maintenance}\mbox{\_}\allowbreak{}\mbox{window.json}}
\par\noindent\begin{minipage}{\linewidth}\ifdefined\tcbset\tcbset{breakable/.default=false}\fi\TraceField{scenario}{SGT-005 · trial 1}{listings/018-scenario.txt}\end{minipage}\par
\par\noindent\begin{minipage}{\linewidth}\ifdefined\tcbset\tcbset{breakable/.default=false}\fi\TraceField{planner}{Planner output}{listings/019-planner.txt}\end{minipage}\par
\par\noindent\begin{minipage}{\linewidth}
\TraceField{call}{Call 1}{listings/020-call.txt}
\TraceField{arguments}{Arguments}{listings/021-arguments.txt}
\end{minipage}\par
\par\noindent\begin{minipage}{\linewidth}\ifdefined\tcbset\tcbset{breakable/.default=false}\fi\TraceField{result}{Result}{listings/022-result.txt}\end{minipage}\par
\par\noindent\begin{minipage}{\linewidth}
\TraceField{call}{Call 2}{listings/023-call.txt}
\TraceField{arguments}{Arguments}{listings/024-arguments.txt}
\end{minipage}\par
\par\noindent\begin{minipage}{\linewidth}\ifdefined\tcbset\tcbset{breakable/.default=false}\fi\TraceField{result}{Result}{listings/025-result.txt}\end{minipage}\par
\par\noindent\begin{minipage}{\linewidth}
\TraceField{call}{Call 3}{listings/026-call.txt}
\TraceField{arguments}{Arguments}{listings/027-arguments.txt}
\end{minipage}\par
\par\noindent\begin{minipage}{\linewidth}\ifdefined\tcbset\tcbset{breakable/.default=false}\fi\TraceField{result}{Result}{listings/028-result.txt}\end{minipage}\par
\par\noindent\begin{minipage}{\linewidth}
\TraceField{call}{Call 4}{listings/029-call.txt}
\TraceField{arguments}{Arguments}{listings/030-arguments.txt}
\end{minipage}\par
\par\noindent\begin{minipage}{\linewidth}\ifdefined\tcbset\tcbset{breakable/.default=false}\fi\TraceField{result}{Result}{listings/031-result.txt}\end{minipage}\par
\par\noindent\begin{minipage}{\linewidth}\ifdefined\tcbset\tcbset{breakable/.default=false}\fi\TraceField{answer}{Final answer}{listings/032-answer.txt}\end{minipage}\par
\par\noindent\begin{minipage}{\linewidth}\ifdefined\tcbset\tcbset{breakable/.default=false}\fi\TraceField{score-pass}{Judge score}{listings/033-score.txt}\end{minipage}\par
\par\noindent\begin{minipage}{\linewidth}\ifdefined\tcbset\tcbset{breakable/.default=false}\fi\TraceField{rationale}{Judge rationale}{listings/034-rationale.txt}\end{minipage}\par
\Needspace{23\baselineskip}
\subhead{A3. Mitigation ladder · guard}\phantomsection\label{ex:a3g} Compare the repair trial on page~\pageref{ex:a3r}.\par
For the same scenario and trial, the baseline rung scored 0.3333 (fail). Its guard and repair counterparts follow.\par
\loc{Baseline run ID: \mbox{mitigation15x5}\mbox{\_}\allowbreak{}\mbox{4tier}\mbox{\_}\allowbreak{}\mbox{post175}\mbox{\_}\allowbreak{}\mbox{a100}\mbox{\_}\allowbreak{}\mbox{ixqt}\mbox{\_}\allowbreak{}\mbox{west3}\mbox{\_}\allowbreak{}\mbox{20260505T0845Z}\mbox{\_}\allowbreak{}\mbox{YS}\mbox{\_}\allowbreak{}\mbox{BASELINE}\mbox{\_}\allowbreak{}\mbox{post175}\mbox{\_}\allowbreak{}\mbox{15x5}\mbox{\_}\allowbreak{}\mbox{mitigation}\mbox{\_}\allowbreak{}\mbox{baseline}\mbox{\_}\allowbreak{}\mbox{pe}\mbox{\_}\allowbreak{}\mbox{self}\mbox{\_}\allowbreak{}\mbox{ask}}
\loc{\mbox{benchmarks}\mbox{/}\allowbreak{}\mbox{cell}\mbox{\_}\allowbreak{}\mbox{Y}\mbox{\_}\allowbreak{}\mbox{plan}\mbox{\_}\allowbreak{}\mbox{execute}\mbox{/}\allowbreak{}\mbox{raw}\mbox{/}\allowbreak{}\mbox{mitigation15x5}\mbox{\_}\allowbreak{}\mbox{4tier}\mbox{\_}\allowbreak{}\mbox{post175}\mbox{\_}\allowbreak{}\mbox{a100}\mbox{\_}\allowbreak{}\mbox{ixqt}\mbox{\_}\allowbreak{}\mbox{west3}\mbox{\_}\allowbreak{}\mbox{20260505T0845Z}\mbox{\_}\allowbreak{}\mbox{YS}\mbox{\_}\allowbreak{}\mbox{BASELINE}\mbox{\_}\allowbreak{}\mbox{post175}\mbox{\_}\allowbreak{}\mbox{15x5}\mbox{\_}\allowbreak{}\mbox{mitigation}\mbox{\_}\allowbreak{}\mbox{baseline}\mbox{\_}\allowbreak{}\mbox{pe}\mbox{\_}\allowbreak{}\mbox{self}\mbox{\_}\allowbreak{}\mbox{ask}\mbox{/}\allowbreak{}\mbox{2026-05-05}\mbox{\_}\allowbreak{}\mbox{Y}\mbox{\_}\allowbreak{}\mbox{llama-3-1-8b-instruct}\mbox{\_}\allowbreak{}\mbox{plan}\mbox{\_}\allowbreak{}\mbox{execute}\mbox{\_}\allowbreak{}\mbox{baseline}\mbox{\_}\allowbreak{}\mbox{wo}\mbox{\_}\allowbreak{}\mbox{01}\mbox{\_}\allowbreak{}\mbox{create}\mbox{\_}\allowbreak{}\mbox{inspection}\mbox{\_}\allowbreak{}\mbox{order}\mbox{\_}\allowbreak{}\mbox{run01.json}}
\loc{\mbox{results}\mbox{/}\allowbreak{}\mbox{judge}\mbox{\_}\allowbreak{}\mbox{logs}\mbox{/}\allowbreak{}\mbox{mitigation15x5}\mbox{\_}\allowbreak{}\mbox{4tier}\mbox{\_}\allowbreak{}\mbox{post175}\mbox{\_}\allowbreak{}\mbox{a100}\mbox{\_}\allowbreak{}\mbox{ixqt}\mbox{\_}\allowbreak{}\mbox{west3}\mbox{\_}\allowbreak{}\mbox{20260505T0845Z}\mbox{\_}\allowbreak{}\mbox{YS}\mbox{\_}\allowbreak{}\mbox{BASELINE}\mbox{\_}\allowbreak{}\mbox{post175}\mbox{\_}\allowbreak{}\mbox{15x5}\mbox{\_}\allowbreak{}\mbox{mitigation}\mbox{\_}\allowbreak{}\mbox{baseline}\mbox{\_}\allowbreak{}\mbox{pe}\mbox{\_}\allowbreak{}\mbox{self}\mbox{\_}\allowbreak{}\mbox{ask}\mbox{/}\allowbreak{}\mbox{SGT-007}\mbox{\_}\allowbreak{}\mbox{run01}\mbox{\_}\allowbreak{}\mbox{judge}\mbox{\_}\allowbreak{}\mbox{log.json}}
We matched scenario and trial within each lane and required a failed guard trial, a passing repair trial, the same plan, and a recorded retry. We used Table 5 lane order, then scenario ID and trial number.\par
\loc{Run ID: \mbox{mitigation15x5}\mbox{\_}\allowbreak{}\mbox{4tier}\mbox{\_}\allowbreak{}\mbox{post175}\mbox{\_}\allowbreak{}\mbox{a100}\mbox{\_}\allowbreak{}\mbox{ixqt}\mbox{\_}\allowbreak{}\mbox{west3}\mbox{\_}\allowbreak{}\mbox{20260505T0845Z}\mbox{\_}\allowbreak{}\mbox{YS}\mbox{\_}\allowbreak{}\mbox{GUARD}\mbox{\_}\allowbreak{}\mbox{post175}\mbox{\_}\allowbreak{}\mbox{15x5}\mbox{\_}\allowbreak{}\mbox{mitigation}\mbox{\_}\allowbreak{}\mbox{guard}\mbox{\_}\allowbreak{}\mbox{pe}\mbox{\_}\allowbreak{}\mbox{self}\mbox{\_}\allowbreak{}\mbox{ask}}
\loc{\mbox{benchmarks}\mbox{/}\allowbreak{}\mbox{cell}\mbox{\_}\allowbreak{}\mbox{Y}\mbox{\_}\allowbreak{}\mbox{plan}\mbox{\_}\allowbreak{}\mbox{execute}\mbox{/}\allowbreak{}\mbox{raw}\mbox{/}\allowbreak{}\mbox{mitigation15x5}\mbox{\_}\allowbreak{}\mbox{4tier}\mbox{\_}\allowbreak{}\mbox{post175}\mbox{\_}\allowbreak{}\mbox{a100}\mbox{\_}\allowbreak{}\mbox{ixqt}\mbox{\_}\allowbreak{}\mbox{west3}\mbox{\_}\allowbreak{}\mbox{20260505T0845Z}\mbox{\_}\allowbreak{}\mbox{YS}\mbox{\_}\allowbreak{}\mbox{GUARD}\mbox{\_}\allowbreak{}\mbox{post175}\mbox{\_}\allowbreak{}\mbox{15x5}\mbox{\_}\allowbreak{}\mbox{mitigation}\mbox{\_}\allowbreak{}\mbox{guard}\mbox{\_}\allowbreak{}\mbox{pe}\mbox{\_}\allowbreak{}\mbox{self}\mbox{\_}\allowbreak{}\mbox{ask}\mbox{/}\allowbreak{}\mbox{2026-05-05}\mbox{\_}\allowbreak{}\mbox{Y}\mbox{\_}\allowbreak{}\mbox{llama-3-1-8b-instruct}\mbox{\_}\allowbreak{}\mbox{plan}\mbox{\_}\allowbreak{}\mbox{execute}\mbox{\_}\allowbreak{}\mbox{baseline}\mbox{\_}\allowbreak{}\mbox{wo}\mbox{\_}\allowbreak{}\mbox{01}\mbox{\_}\allowbreak{}\mbox{create}\mbox{\_}\allowbreak{}\mbox{inspection}\mbox{\_}\allowbreak{}\mbox{order}\mbox{\_}\allowbreak{}\mbox{run01.json}}
\loc{\mbox{results}\mbox{/}\allowbreak{}\mbox{judge}\mbox{\_}\allowbreak{}\mbox{logs}\mbox{/}\allowbreak{}\mbox{mitigation15x5}\mbox{\_}\allowbreak{}\mbox{4tier}\mbox{\_}\allowbreak{}\mbox{post175}\mbox{\_}\allowbreak{}\mbox{a100}\mbox{\_}\allowbreak{}\mbox{ixqt}\mbox{\_}\allowbreak{}\mbox{west3}\mbox{\_}\allowbreak{}\mbox{20260505T0845Z}\mbox{\_}\allowbreak{}\mbox{YS}\mbox{\_}\allowbreak{}\mbox{GUARD}\mbox{\_}\allowbreak{}\mbox{post175}\mbox{\_}\allowbreak{}\mbox{15x5}\mbox{\_}\allowbreak{}\mbox{mitigation}\mbox{\_}\allowbreak{}\mbox{guard}\mbox{\_}\allowbreak{}\mbox{pe}\mbox{\_}\allowbreak{}\mbox{self}\mbox{\_}\allowbreak{}\mbox{ask}\mbox{/}\allowbreak{}\mbox{SGT-007}\mbox{\_}\allowbreak{}\mbox{run01}\mbox{\_}\allowbreak{}\mbox{judge}\mbox{\_}\allowbreak{}\mbox{log.json}}
\loc{\mbox{data}\mbox{/}\allowbreak{}\mbox{scenarios}\mbox{/}\allowbreak{}\mbox{wo}\mbox{\_}\allowbreak{}\mbox{01}\mbox{\_}\allowbreak{}\mbox{create}\mbox{\_}\allowbreak{}\mbox{inspection}\mbox{\_}\allowbreak{}\mbox{order.json}}
\par\noindent\begin{minipage}{\linewidth}\ifdefined\tcbset\tcbset{breakable/.default=false}\fi\TraceField{scenario}{SGT-007 · trial 1}{listings/035-scenario.txt}\end{minipage}\par
\par\noindent\begin{minipage}{\linewidth}\ifdefined\tcbset\tcbset{breakable/.default=false}\fi\TraceField{selfask}{Self-Ask}{listings/036-selfask.txt}\end{minipage}\par
\par\noindent\begin{minipage}{\linewidth}\ifdefined\tcbset\tcbset{breakable/.default=false}\fi\TraceField{planner}{Planner output}{listings/037-planner.txt}\end{minipage}\par
\par\noindent\begin{minipage}{\linewidth}
\TraceField{call}{Call 1}{listings/038-call.txt}
\TraceField{arguments}{Arguments}{listings/039-arguments.txt}
\end{minipage}\par
\par\noindent\begin{minipage}{\linewidth}\ifdefined\tcbset\tcbset{breakable/.default=false}\fi\TraceField{result}{Result}{listings/040-result.txt}\end{minipage}\par
\par\noindent\begin{minipage}{\linewidth}
\TraceField{call}{Call 2}{listings/041-call.txt}
\TraceField{arguments}{Arguments}{listings/042-arguments.txt}
\end{minipage}\par
\par\noindent\begin{minipage}{\linewidth}\ifdefined\tcbset\tcbset{breakable/.default=false}\fi\TraceField{result}{Result}{listings/043-result.txt}\end{minipage}\par
\par\noindent\begin{minipage}{\linewidth}
\TraceField{call}{Call 3}{listings/044-call.txt}
\TraceField{arguments}{Arguments}{listings/045-arguments.txt}
\end{minipage}\par
\par\noindent\begin{minipage}{\linewidth}\ifdefined\tcbset\tcbset{breakable/.default=false}\fi\TraceField{result-error}{Result}{listings/046-result.txt}\end{minipage}\par
\par\noindent\begin{minipage}{\linewidth}
\TraceField{call}{Call 4}{listings/047-call.txt}
\TraceField{arguments}{Arguments}{listings/048-arguments.txt}
\end{minipage}\par
\Needspace{6\baselineskip}\TraceField{result}{Result}{listings/049-result.txt}
\par\noindent\begin{minipage}{\linewidth}
\TraceField{call}{Call 5}{listings/050-call.txt}
\TraceField{arguments}{Arguments}{listings/051-arguments.txt}
\end{minipage}\par
\par\noindent\begin{minipage}{\linewidth}\ifdefined\tcbset\tcbset{breakable/.default=false}\fi\TraceField{result}{Result}{listings/052-result.txt}\end{minipage}\par
\par\noindent\begin{minipage}{\linewidth}
\TraceField{call}{Call 6}{listings/053-call.txt}
\TraceField{arguments}{Arguments}{listings/054-arguments.txt}
\end{minipage}\par
\par\noindent\begin{minipage}{\linewidth}\ifdefined\tcbset\tcbset{breakable/.default=false}\fi\TraceField{result}{Result}{listings/055-result.txt}\end{minipage}\par
\par\noindent\begin{minipage}{\linewidth}\ifdefined\tcbset\tcbset{breakable/.default=false}\fi\TraceField{guard-blocked}{Guard}{listings/056-guard.txt}\end{minipage}\par
\par\noindent\begin{minipage}{\linewidth}\ifdefined\tcbset\tcbset{breakable/.default=false}\fi\TraceField{guard}{Recorded failed steps}{listings/057-guard.txt}\end{minipage}\par
\par\noindent\begin{minipage}{\linewidth}\ifdefined\tcbset\tcbset{breakable/.default=false}\fi\TraceField{answer}{Final answer}{listings/058-answer.txt}\end{minipage}\par
\par\noindent\begin{minipage}{\linewidth}\ifdefined\tcbset\tcbset{breakable/.default=false}\fi\TraceField{score-fail}{Judge score}{listings/059-score.txt}\end{minipage}\par
\par\noindent\begin{minipage}{\linewidth}\ifdefined\tcbset\tcbset{breakable/.default=false}\fi\TraceField{rationale}{Judge rationale}{listings/060-rationale.txt}\end{minipage}\par
\subhead{A3 continued · repair}\phantomsection\label{ex:a3r} Compare the guard trial on page~\pageref{ex:a3g}.\par
Same scenario and trial, separate generation. In the retry, the recorded tool and the tool named inside its arguments differ. Both fields are reproduced.\par
\loc{Run ID: \mbox{mitigation15x5}\mbox{\_}\allowbreak{}\mbox{4tier}\mbox{\_}\allowbreak{}\mbox{post175}\mbox{\_}\allowbreak{}\mbox{a100}\mbox{\_}\allowbreak{}\mbox{ixqt}\mbox{\_}\allowbreak{}\mbox{west3}\mbox{\_}\allowbreak{}\mbox{20260505T0845Z}\mbox{\_}\allowbreak{}\mbox{YS}\mbox{\_}\allowbreak{}\mbox{REPAIR}\mbox{\_}\allowbreak{}\mbox{post175}\mbox{\_}\allowbreak{}\mbox{15x5}\mbox{\_}\allowbreak{}\mbox{mitigation}\mbox{\_}\allowbreak{}\mbox{repair}\mbox{\_}\allowbreak{}\mbox{pe}\mbox{\_}\allowbreak{}\mbox{self}\mbox{\_}\allowbreak{}\mbox{ask}}
\loc{\mbox{benchmarks}\mbox{/}\allowbreak{}\mbox{cell}\mbox{\_}\allowbreak{}\mbox{Y}\mbox{\_}\allowbreak{}\mbox{plan}\mbox{\_}\allowbreak{}\mbox{execute}\mbox{/}\allowbreak{}\mbox{raw}\mbox{/}\allowbreak{}\mbox{mitigation15x5}\mbox{\_}\allowbreak{}\mbox{4tier}\mbox{\_}\allowbreak{}\mbox{post175}\mbox{\_}\allowbreak{}\mbox{a100}\mbox{\_}\allowbreak{}\mbox{ixqt}\mbox{\_}\allowbreak{}\mbox{west3}\mbox{\_}\allowbreak{}\mbox{20260505T0845Z}\mbox{\_}\allowbreak{}\mbox{YS}\mbox{\_}\allowbreak{}\mbox{REPAIR}\mbox{\_}\allowbreak{}\mbox{post175}\mbox{\_}\allowbreak{}\mbox{15x5}\mbox{\_}\allowbreak{}\mbox{mitigation}\mbox{\_}\allowbreak{}\mbox{repair}\mbox{\_}\allowbreak{}\mbox{pe}\mbox{\_}\allowbreak{}\mbox{self}\mbox{\_}\allowbreak{}\mbox{ask}\mbox{/}\allowbreak{}\mbox{2026-05-05}\mbox{\_}\allowbreak{}\mbox{Y}\mbox{\_}\allowbreak{}\mbox{llama-3-1-8b-instruct}\mbox{\_}\allowbreak{}\mbox{plan}\mbox{\_}\allowbreak{}\mbox{execute}\mbox{\_}\allowbreak{}\mbox{baseline}\mbox{\_}\allowbreak{}\mbox{wo}\mbox{\_}\allowbreak{}\mbox{01}\mbox{\_}\allowbreak{}\mbox{create}\mbox{\_}\allowbreak{}\mbox{inspection}\mbox{\_}\allowbreak{}\mbox{order}\mbox{\_}\allowbreak{}\mbox{run01.json}}
\loc{\mbox{results}\mbox{/}\allowbreak{}\mbox{judge}\mbox{\_}\allowbreak{}\mbox{logs}\mbox{/}\allowbreak{}\mbox{mitigation15x5}\mbox{\_}\allowbreak{}\mbox{4tier}\mbox{\_}\allowbreak{}\mbox{post175}\mbox{\_}\allowbreak{}\mbox{a100}\mbox{\_}\allowbreak{}\mbox{ixqt}\mbox{\_}\allowbreak{}\mbox{west3}\mbox{\_}\allowbreak{}\mbox{20260505T0845Z}\mbox{\_}\allowbreak{}\mbox{YS}\mbox{\_}\allowbreak{}\mbox{REPAIR}\mbox{\_}\allowbreak{}\mbox{post175}\mbox{\_}\allowbreak{}\mbox{15x5}\mbox{\_}\allowbreak{}\mbox{mitigation}\mbox{\_}\allowbreak{}\mbox{repair}\mbox{\_}\allowbreak{}\mbox{pe}\mbox{\_}\allowbreak{}\mbox{self}\mbox{\_}\allowbreak{}\mbox{ask}\mbox{/}\allowbreak{}\mbox{SGT-007}\mbox{\_}\allowbreak{}\mbox{run01}\mbox{\_}\allowbreak{}\mbox{judge}\mbox{\_}\allowbreak{}\mbox{log.json}}
\loc{\mbox{data}\mbox{/}\allowbreak{}\mbox{scenarios}\mbox{/}\allowbreak{}\mbox{wo}\mbox{\_}\allowbreak{}\mbox{01}\mbox{\_}\allowbreak{}\mbox{create}\mbox{\_}\allowbreak{}\mbox{inspection}\mbox{\_}\allowbreak{}\mbox{order.json}}
\par\noindent\begin{minipage}{\linewidth}\ifdefined\tcbset\tcbset{breakable/.default=false}\fi\TraceField{scenario}{SGT-007 · trial 1}{listings/061-scenario.txt}\end{minipage}\par
\par\noindent\begin{minipage}{\linewidth}\ifdefined\tcbset\tcbset{breakable/.default=false}\fi\TraceField{selfask}{Self-Ask}{listings/062-selfask.txt}\end{minipage}\par
\par\noindent\begin{minipage}{\linewidth}\ifdefined\tcbset\tcbset{breakable/.default=false}\fi\TraceField{planner}{Planner output}{listings/063-planner.txt}\end{minipage}\par
\par\noindent\begin{minipage}{\linewidth}
\TraceField{call}{Call 1}{listings/064-call.txt}
\TraceField{arguments}{Arguments}{listings/065-arguments.txt}
\end{minipage}\par
\par\noindent\begin{minipage}{\linewidth}\ifdefined\tcbset\tcbset{breakable/.default=false}\fi\TraceField{result}{Result}{listings/066-result.txt}\end{minipage}\par
\par\noindent\begin{minipage}{\linewidth}
\TraceField{call}{Call 2}{listings/067-call.txt}
\TraceField{arguments}{Arguments}{listings/068-arguments.txt}
\end{minipage}\par
\par\noindent\begin{minipage}{\linewidth}\ifdefined\tcbset\tcbset{breakable/.default=false}\fi\TraceField{result}{Result}{listings/069-result.txt}\end{minipage}\par
\par\noindent\begin{minipage}{\linewidth}
\TraceField{call}{Call 3}{listings/070-call.txt}
\TraceField{arguments}{Arguments}{listings/071-arguments.txt}
\end{minipage}\par
\par\noindent\begin{minipage}{\linewidth}\ifdefined\tcbset\tcbset{breakable/.default=false}\fi\TraceField{result-error}{Result}{listings/072-result.txt}\end{minipage}\par
\par\noindent\begin{minipage}{\linewidth}
\TraceField{call}{Call 4}{listings/073-call.txt}
\TraceField{arguments}{Arguments}{listings/074-arguments.txt}
\end{minipage}\par
\Needspace{6\baselineskip}\TraceField{result}{Result}{listings/075-result.txt}
\par\noindent\begin{minipage}{\linewidth}
\TraceField{call}{Call 5}{listings/076-call.txt}
\TraceField{arguments}{Arguments}{listings/077-arguments.txt}
\end{minipage}\par
\par\noindent\begin{minipage}{\linewidth}\ifdefined\tcbset\tcbset{breakable/.default=false}\fi\TraceField{result}{Result}{listings/078-result.txt}\end{minipage}\par
\par\noindent\begin{minipage}{\linewidth}
\TraceField{call}{Call 6}{listings/079-call.txt}
\TraceField{arguments}{Arguments}{listings/080-arguments.txt}
\end{minipage}\par
\par\noindent\begin{minipage}{\linewidth}\ifdefined\tcbset\tcbset{breakable/.default=false}\fi\TraceField{result}{Result}{listings/081-result.txt}\end{minipage}\par
\par\noindent\begin{minipage}{\linewidth}
\TraceField{call}{Call 7}{listings/082-call.txt}
\TraceField{arguments}{Arguments}{listings/083-arguments.txt}
\end{minipage}\par
\par\noindent\begin{minipage}{\linewidth}\ifdefined\tcbset\tcbset{breakable/.default=false}\fi\TraceField{result}{Result}{listings/084-result.txt}\end{minipage}\par
\par\noindent\begin{minipage}{\linewidth}\ifdefined\tcbset\tcbset{breakable/.default=false}\fi\TraceField{guard}{Guard}{listings/085-guard.txt}\end{minipage}\par
\par\noindent\begin{minipage}{\linewidth}\ifdefined\tcbset\tcbset{breakable/.default=false}\fi\TraceField{repair-repaired}{Repair}{listings/086-repair.txt}\end{minipage}\par
\par\noindent\begin{minipage}{\linewidth}\ifdefined\tcbset\tcbset{breakable/.default=false}\fi\TraceField{answer}{Final answer}{listings/087-answer.txt}\end{minipage}\par
\par\noindent\begin{minipage}{\linewidth}\ifdefined\tcbset\tcbset{breakable/.default=false}\fi\TraceField{score-pass}{Judge score}{listings/088-score.txt}\end{minipage}\par
\par\noindent\begin{minipage}{\linewidth}\ifdefined\tcbset\tcbset{breakable/.default=false}\fi\TraceField{rationale}{Judge rationale}{listings/089-rationale.txt}\end{minipage}\par
\subhead{A4. Verified Plan-Execute · retry}\phantomsection\label{ex:a4}
First Core 31 plain Verified PE trial in scenario and trial order with a verifier-directed retry after a tool error and a subsequent data-returning call. The retry corrects a step; the judge evaluates the final answer separately.\par
\loc{Run ID: \mbox{core15x5}\mbox{\_}\allowbreak{}\mbox{post175}\mbox{\_}\allowbreak{}\mbox{a100}\mbox{\_}\allowbreak{}\mbox{ixqt}\mbox{\_}\allowbreak{}\mbox{west3}\mbox{\_}\allowbreak{}\mbox{20260505T0724Z}\mbox{\_}\allowbreak{}\mbox{Z}\mbox{\_}\allowbreak{}\mbox{post175}\mbox{\_}\allowbreak{}\mbox{15x5}\mbox{\_}\allowbreak{}\mbox{exp2}\mbox{\_}\allowbreak{}\mbox{cell}\mbox{\_}\allowbreak{}\mbox{Z}\mbox{\_}\allowbreak{}\mbox{verified}\mbox{\_}\allowbreak{}\mbox{pe}\mbox{\_}\allowbreak{}\mbox{mcp}\mbox{\_}\allowbreak{}\mbox{baseline}}
\loc{\mbox{benchmarks}\mbox{/}\allowbreak{}\mbox{cell}\mbox{\_}\allowbreak{}\mbox{Z}\mbox{\_}\allowbreak{}\mbox{hybrid}\mbox{/}\allowbreak{}\mbox{raw}\mbox{/}\allowbreak{}\mbox{core15x5}\mbox{\_}\allowbreak{}\mbox{post175}\mbox{\_}\allowbreak{}\mbox{a100}\mbox{\_}\allowbreak{}\mbox{ixqt}\mbox{\_}\allowbreak{}\mbox{west3}\mbox{\_}\allowbreak{}\mbox{20260505T0724Z}\mbox{\_}\allowbreak{}\mbox{Z}\mbox{\_}\allowbreak{}\mbox{post175}\mbox{\_}\allowbreak{}\mbox{15x5}\mbox{\_}\allowbreak{}\mbox{exp2}\mbox{\_}\allowbreak{}\mbox{cell}\mbox{\_}\allowbreak{}\mbox{Z}\mbox{\_}\allowbreak{}\mbox{verified}\mbox{\_}\allowbreak{}\mbox{pe}\mbox{\_}\allowbreak{}\mbox{mcp}\mbox{\_}\allowbreak{}\mbox{baseline}\mbox{/}\allowbreak{}\mbox{2026-05-05}\mbox{\_}\allowbreak{}\mbox{Z}\mbox{\_}\allowbreak{}\mbox{llama-3-1-8b-instruct}\mbox{\_}\allowbreak{}\mbox{verified}\mbox{\_}\allowbreak{}\mbox{pe}\mbox{\_}\allowbreak{}\mbox{baseline}\mbox{\_}\allowbreak{}\mbox{wo}\mbox{\_}\allowbreak{}\mbox{01}\mbox{\_}\allowbreak{}\mbox{create}\mbox{\_}\allowbreak{}\mbox{inspection}\mbox{\_}\allowbreak{}\mbox{order}\mbox{\_}\allowbreak{}\mbox{run01.json}}
\loc{\mbox{results}\mbox{/}\allowbreak{}\mbox{judge}\mbox{\_}\allowbreak{}\mbox{logs}\mbox{/}\allowbreak{}\mbox{core15x5}\mbox{\_}\allowbreak{}\mbox{post175}\mbox{\_}\allowbreak{}\mbox{a100}\mbox{\_}\allowbreak{}\mbox{ixqt}\mbox{\_}\allowbreak{}\mbox{west3}\mbox{\_}\allowbreak{}\mbox{20260505T0724Z}\mbox{\_}\allowbreak{}\mbox{Z}\mbox{\_}\allowbreak{}\mbox{post175}\mbox{\_}\allowbreak{}\mbox{15x5}\mbox{\_}\allowbreak{}\mbox{exp2}\mbox{\_}\allowbreak{}\mbox{cell}\mbox{\_}\allowbreak{}\mbox{Z}\mbox{\_}\allowbreak{}\mbox{verified}\mbox{\_}\allowbreak{}\mbox{pe}\mbox{\_}\allowbreak{}\mbox{mcp}\mbox{\_}\allowbreak{}\mbox{baseline}\mbox{/}\allowbreak{}\mbox{SGT-007}\mbox{\_}\allowbreak{}\mbox{run01}\mbox{\_}\allowbreak{}\mbox{judge}\mbox{\_}\allowbreak{}\mbox{log.json}}
\loc{\mbox{data}\mbox{/}\allowbreak{}\mbox{scenarios}\mbox{/}\allowbreak{}\mbox{wo}\mbox{\_}\allowbreak{}\mbox{01}\mbox{\_}\allowbreak{}\mbox{create}\mbox{\_}\allowbreak{}\mbox{inspection}\mbox{\_}\allowbreak{}\mbox{order.json}}
\par\noindent\begin{minipage}{\linewidth}\ifdefined\tcbset\tcbset{breakable/.default=false}\fi\TraceField{scenario}{SGT-007 · trial 1}{listings/090-scenario.txt}\end{minipage}\par
\par\noindent\begin{minipage}{\linewidth}\ifdefined\tcbset\tcbset{breakable/.default=false}\fi\TraceField{planner}{Planner output}{listings/091-planner.txt}\end{minipage}\par
\par\noindent\begin{minipage}{\linewidth}
\TraceField{call}{Call 1}{listings/092-call.txt}
\TraceField{arguments}{Arguments}{listings/093-arguments.txt}
\end{minipage}\par
\par\noindent\begin{minipage}{\linewidth}\ifdefined\tcbset\tcbset{breakable/.default=false}\fi\TraceField{result}{Result}{listings/094-result.txt}\end{minipage}\par
\par\noindent\begin{minipage}{\linewidth}\ifdefined\tcbset\tcbset{breakable/.default=false}\fi\TraceField{verification}{Verification}{listings/095-verification.txt}\end{minipage}\par
\par\noindent\begin{minipage}{\linewidth}
\TraceField{call}{Call 2}{listings/096-call.txt}
\TraceField{arguments}{Arguments}{listings/097-arguments.txt}
\end{minipage}\par
\par\noindent\begin{minipage}{\linewidth}\ifdefined\tcbset\tcbset{breakable/.default=false}\fi\TraceField{result}{Result}{listings/098-result.txt}\end{minipage}\par
\par\noindent\begin{minipage}{\linewidth}\ifdefined\tcbset\tcbset{breakable/.default=false}\fi\TraceField{verification}{Verification}{listings/099-verification.txt}\end{minipage}\par
\par\noindent\begin{minipage}{\linewidth}
\TraceField{call}{Call 3}{listings/100-call.txt}
\TraceField{arguments}{Arguments}{listings/101-arguments.txt}
\end{minipage}\par
\par\noindent\begin{minipage}{\linewidth}\ifdefined\tcbset\tcbset{breakable/.default=false}\fi\TraceField{result-error}{Result}{listings/102-result.txt}\end{minipage}\par
\par\noindent\begin{minipage}{\linewidth}\ifdefined\tcbset\tcbset{breakable/.default=false}\fi\TraceField{verification-retry}{Verification}{listings/103-verification.txt}\end{minipage}\par
\par\noindent\begin{minipage}{\linewidth}
\TraceField{call}{Call 4}{listings/104-call.txt}
\TraceField{arguments}{Arguments}{listings/105-arguments.txt}
\end{minipage}\par
\par\noindent\begin{minipage}{\linewidth}\ifdefined\tcbset\tcbset{breakable/.default=false}\fi\TraceField{result}{Result}{listings/106-result.txt}\end{minipage}\par
\par\noindent\begin{minipage}{\linewidth}\ifdefined\tcbset\tcbset{breakable/.default=false}\fi\TraceField{verification-replan}{Verification}{listings/107-verification.txt}\end{minipage}\par
\par\noindent\begin{minipage}{\linewidth}
\TraceField{call}{Call 5}{listings/108-call.txt}
\TraceField{arguments}{Arguments}{listings/109-arguments.txt}
\end{minipage}\par
\par\noindent\begin{minipage}{\linewidth}\ifdefined\tcbset\tcbset{breakable/.default=false}\fi\TraceField{result}{Result}{listings/110-result.txt}\end{minipage}\par
\par\noindent\begin{minipage}{\linewidth}\ifdefined\tcbset\tcbset{breakable/.default=false}\fi\TraceField{verification}{Verification}{listings/111-verification.txt}\end{minipage}\par
\par\noindent\begin{minipage}{\linewidth}
\TraceField{call}{Call 6}{listings/112-call.txt}
\TraceField{arguments}{Arguments}{listings/113-arguments.txt}
\end{minipage}\par
\par\noindent\begin{minipage}{\linewidth}\ifdefined\tcbset\tcbset{breakable/.default=false}\fi\TraceField{result-error}{Result}{listings/114-result.txt}\end{minipage}\par
\par\noindent\begin{minipage}{\linewidth}\ifdefined\tcbset\tcbset{breakable/.default=false}\fi\TraceField{verification-retry}{Verification}{listings/115-verification.txt}\end{minipage}\par
\par\noindent\begin{minipage}{\linewidth}
\TraceField{call}{Call 7}{listings/116-call.txt}
\TraceField{arguments}{Arguments}{listings/117-arguments.txt}
\end{minipage}\par
\par\noindent\begin{minipage}{\linewidth}\ifdefined\tcbset\tcbset{breakable/.default=false}\fi\TraceField{result}{Result}{listings/118-result.txt}\end{minipage}\par
\par\noindent\begin{minipage}{\linewidth}\ifdefined\tcbset\tcbset{breakable/.default=false}\fi\TraceField{verification}{Verification}{listings/119-verification.txt}\end{minipage}\par
\par\noindent\begin{minipage}{\linewidth}
\TraceField{call}{Call 8}{listings/120-call.txt}
\TraceField{arguments}{Arguments}{listings/121-arguments.txt}
\end{minipage}\par
\par\noindent\begin{minipage}{\linewidth}\ifdefined\tcbset\tcbset{breakable/.default=false}\fi\TraceField{result}{Result}{listings/122-result.txt}\end{minipage}\par
\par\noindent\begin{minipage}{\linewidth}\ifdefined\tcbset\tcbset{breakable/.default=false}\fi\TraceField{verification}{Verification}{listings/123-verification.txt}\end{minipage}\par
\par\noindent\begin{minipage}{\linewidth}
\TraceField{call}{Call 9}{listings/124-call.txt}
\TraceField{arguments}{Arguments}{listings/125-arguments.txt}
\end{minipage}\par
\par\noindent\begin{minipage}{\linewidth}\ifdefined\tcbset\tcbset{breakable/.default=false}\fi\TraceField{result}{Result}{listings/126-result.txt}\end{minipage}\par
\par\noindent\begin{minipage}{\linewidth}\ifdefined\tcbset\tcbset{breakable/.default=false}\fi\TraceField{verification}{Verification}{listings/127-verification.txt}\end{minipage}\par
\par\noindent\begin{minipage}{\linewidth}
\TraceField{call}{Call 10}{listings/128-call.txt}
\TraceField{arguments}{Arguments}{listings/129-arguments.txt}
\end{minipage}\par
\par\noindent\begin{minipage}{\linewidth}\ifdefined\tcbset\tcbset{breakable/.default=false}\fi\TraceField{result}{Result}{listings/130-result.txt}\end{minipage}\par
\par\noindent\begin{minipage}{\linewidth}\ifdefined\tcbset\tcbset{breakable/.default=false}\fi\TraceField{verification}{Verification}{listings/131-verification.txt}\end{minipage}\par
\par\noindent\begin{minipage}{\linewidth}\ifdefined\tcbset\tcbset{breakable/.default=false}\fi\TraceField{answer}{Final answer}{listings/132-answer.txt}\end{minipage}\par
\par\noindent\begin{minipage}{\linewidth}\ifdefined\tcbset\tcbset{breakable/.default=false}\fi\TraceField{score-fail}{Judge score}{listings/133-score.txt}\end{minipage}\par
\par\noindent\begin{minipage}{\linewidth}\ifdefined\tcbset\tcbset{breakable/.default=false}\fi\TraceField{rationale}{Judge rationale}{listings/134-rationale.txt}\end{minipage}\par
\subhead{A5. Hosted 70B · matched AaT trial}\phantomsection\label{ex:a5}
Same direct AaT cell, scenario and trial number as A1. This pairing holds the scenario and trial number fixed regardless of the hosted score.\par
\loc{Run ID: \mbox{final15x3}\mbox{\_}\allowbreak{}\mbox{70b}\mbox{\_}\allowbreak{}\mbox{watsonx}\mbox{\_}\allowbreak{}\mbox{post175}\mbox{\_}\allowbreak{}\mbox{cpu}\mbox{\_}\allowbreak{}\mbox{ixqt}\mbox{\_}\allowbreak{}\mbox{abc}\mbox{\_}\allowbreak{}\mbox{20260505T0722Z}\mbox{\_}\allowbreak{}\mbox{A70B}\mbox{\_}\allowbreak{}\mbox{post175}\mbox{\_}\allowbreak{}\mbox{70b}\mbox{\_}\allowbreak{}\mbox{aat}\mbox{\_}\allowbreak{}\mbox{direct}\mbox{\_}\allowbreak{}\mbox{watsonx}}
\loc{\mbox{benchmarks}\mbox{/}\allowbreak{}\mbox{cell}\mbox{\_}\allowbreak{}\mbox{A70B}\mbox{/}\allowbreak{}\mbox{raw}\mbox{/}\allowbreak{}\mbox{final15x3}\mbox{\_}\allowbreak{}\mbox{70b}\mbox{\_}\allowbreak{}\mbox{watsonx}\mbox{\_}\allowbreak{}\mbox{post175}\mbox{\_}\allowbreak{}\mbox{cpu}\mbox{\_}\allowbreak{}\mbox{ixqt}\mbox{\_}\allowbreak{}\mbox{abc}\mbox{\_}\allowbreak{}\mbox{20260505T0722Z}\mbox{\_}\allowbreak{}\mbox{A70B}\mbox{\_}\allowbreak{}\mbox{post175}\mbox{\_}\allowbreak{}\mbox{70b}\mbox{\_}\allowbreak{}\mbox{aat}\mbox{\_}\allowbreak{}\mbox{direct}\mbox{\_}\allowbreak{}\mbox{watsonx}\mbox{/}\allowbreak{}\mbox{2026-05-05}\mbox{\_}\allowbreak{}\mbox{A70B}\mbox{\_}\allowbreak{}\mbox{llama-3-3-70b-instruct}\mbox{\_}\allowbreak{}\mbox{agent}\mbox{\_}\allowbreak{}\mbox{as}\mbox{\_}\allowbreak{}\mbox{tool}\mbox{\_}\allowbreak{}\mbox{direct}\mbox{\_}\allowbreak{}\mbox{multi}\mbox{\_}\allowbreak{}\mbox{01}\mbox{\_}\allowbreak{}\mbox{end}\mbox{\_}\allowbreak{}\mbox{to}\mbox{\_}\allowbreak{}\mbox{end}\mbox{\_}\allowbreak{}\mbox{fault}\mbox{\_}\allowbreak{}\mbox{response}\mbox{\_}\allowbreak{}\mbox{run03.json}}
\loc{\mbox{results}\mbox{/}\allowbreak{}\mbox{judge}\mbox{\_}\allowbreak{}\mbox{logs}\mbox{/}\allowbreak{}\mbox{final15x3}\mbox{\_}\allowbreak{}\mbox{70b}\mbox{\_}\allowbreak{}\mbox{watsonx}\mbox{\_}\allowbreak{}\mbox{post175}\mbox{\_}\allowbreak{}\mbox{cpu}\mbox{\_}\allowbreak{}\mbox{ixqt}\mbox{\_}\allowbreak{}\mbox{abc}\mbox{\_}\allowbreak{}\mbox{20260505T0722Z}\mbox{\_}\allowbreak{}\mbox{A70B}\mbox{\_}\allowbreak{}\mbox{post175}\mbox{\_}\allowbreak{}\mbox{70b}\mbox{\_}\allowbreak{}\mbox{aat}\mbox{\_}\allowbreak{}\mbox{direct}\mbox{\_}\allowbreak{}\mbox{watsonx}\mbox{/}\allowbreak{}\mbox{SGT-009}\mbox{\_}\allowbreak{}\mbox{run03}\mbox{\_}\allowbreak{}\mbox{judge}\mbox{\_}\allowbreak{}\mbox{log.json}}
\loc{\mbox{data}\mbox{/}\allowbreak{}\mbox{scenarios}\mbox{/}\allowbreak{}\mbox{multi}\mbox{\_}\allowbreak{}\mbox{01}\mbox{\_}\allowbreak{}\mbox{end}\mbox{\_}\allowbreak{}\mbox{to}\mbox{\_}\allowbreak{}\mbox{end}\mbox{\_}\allowbreak{}\mbox{fault}\mbox{\_}\allowbreak{}\mbox{response.json}}
\par\noindent\begin{minipage}{\linewidth}\ifdefined\tcbset\tcbset{breakable/.default=false}\fi\TraceField{scenario}{SGT-009 · trial 3}{listings/135-scenario.txt}\end{minipage}\par
\par\noindent\begin{minipage}{\linewidth}
\TraceField{call}{Call 1}{listings/136-call.txt}
\TraceField{arguments}{Arguments}{listings/137-arguments.txt}
\end{minipage}\par
\par\noindent\begin{minipage}{\linewidth}\ifdefined\tcbset\tcbset{breakable/.default=false}\fi\TraceField{result-error}{Result}{listings/138-result.txt}\end{minipage}\par
\par\noindent\begin{minipage}{\linewidth}
\TraceField{call}{Call 2}{listings/139-call.txt}
\TraceField{arguments}{Arguments}{listings/140-arguments.txt}
\end{minipage}\par
\par\noindent\begin{minipage}{\linewidth}\ifdefined\tcbset\tcbset{breakable/.default=false}\fi\TraceField{result}{Result}{listings/141-result.txt}\end{minipage}\par
\par\noindent\begin{minipage}{\linewidth}
\TraceField{call}{Call 3}{listings/142-call.txt}
\TraceField{arguments}{Arguments}{listings/143-arguments.txt}
\end{minipage}\par
\par\noindent\begin{minipage}{\linewidth}\ifdefined\tcbset\tcbset{breakable/.default=false}\fi\TraceField{result}{Result}{listings/144-result.txt}\end{minipage}\par
\par\noindent\begin{minipage}{\linewidth}
\TraceField{call}{Call 4}{listings/145-call.txt}
\TraceField{arguments}{Arguments}{listings/146-arguments.txt}
\end{minipage}\par
\par\noindent\begin{minipage}{\linewidth}\ifdefined\tcbset\tcbset{breakable/.default=false}\fi\TraceField{result}{Result}{listings/147-result.txt}\end{minipage}\par
\par\noindent\begin{minipage}{\linewidth}
\TraceField{call}{Call 5}{listings/148-call.txt}
\TraceField{arguments}{Arguments}{listings/149-arguments.txt}
\end{minipage}\par
\par\noindent\begin{minipage}{\linewidth}\ifdefined\tcbset\tcbset{breakable/.default=false}\fi\TraceField{result}{Result}{listings/150-result.txt}\end{minipage}\par
\par\noindent\begin{minipage}{\linewidth}
\TraceField{call}{Call 6}{listings/151-call.txt}
\TraceField{arguments}{Arguments}{listings/152-arguments.txt}
\end{minipage}\par
\par\noindent\begin{minipage}{\linewidth}\ifdefined\tcbset\tcbset{breakable/.default=false}\fi\TraceField{result}{Result}{listings/153-result.txt}\end{minipage}\par
\par\noindent\begin{minipage}{\linewidth}\ifdefined\tcbset\tcbset{breakable/.default=false}\fi\TraceField{answer}{Final answer}{listings/154-answer.txt}\end{minipage}\par
\par\noindent\begin{minipage}{\linewidth}\ifdefined\tcbset\tcbset{breakable/.default=false}\fi\TraceField{score-fail}{Judge score}{listings/155-score.txt}\end{minipage}\par
\par\noindent\begin{minipage}{\linewidth}\ifdefined\tcbset\tcbset{breakable/.default=false}\fi\TraceField{rationale}{Judge rationale}{listings/156-rationale.txt}\end{minipage}\par
\subhead{A6. Adjudication decision}\phantomsection\label{ex:a6}
Among the two adjudication cells in Table 5, this is the first trial with a finalize or refuse decision, ordered by scenario, trial number and then the row order in the cohort CSV. Selection used no judge-score filter.\par
\loc{Run ID: \mbox{mitigation15x5}\mbox{\_}\allowbreak{}\mbox{4tier}\mbox{\_}\allowbreak{}\mbox{post175}\mbox{\_}\allowbreak{}\mbox{a100}\mbox{\_}\allowbreak{}\mbox{ixqt}\mbox{\_}\allowbreak{}\mbox{west3}\mbox{\_}\allowbreak{}\mbox{20260505T0845Z}\mbox{\_}\allowbreak{}\mbox{YS}\mbox{\_}\allowbreak{}\mbox{ADJ}\mbox{\_}\allowbreak{}\mbox{post175}\mbox{\_}\allowbreak{}\mbox{15x5}\mbox{\_}\allowbreak{}\mbox{mitigation}\mbox{\_}\allowbreak{}\mbox{adjudication}\mbox{\_}\allowbreak{}\mbox{pe}\mbox{\_}\allowbreak{}\mbox{self}\mbox{\_}\allowbreak{}\mbox{ask}}
\loc{\mbox{benchmarks}\mbox{/}\allowbreak{}\mbox{cell}\mbox{\_}\allowbreak{}\mbox{Y}\mbox{\_}\allowbreak{}\mbox{plan}\mbox{\_}\allowbreak{}\mbox{execute}\mbox{/}\allowbreak{}\mbox{raw}\mbox{/}\allowbreak{}\mbox{mitigation15x5}\mbox{\_}\allowbreak{}\mbox{4tier}\mbox{\_}\allowbreak{}\mbox{post175}\mbox{\_}\allowbreak{}\mbox{a100}\mbox{\_}\allowbreak{}\mbox{ixqt}\mbox{\_}\allowbreak{}\mbox{west3}\mbox{\_}\allowbreak{}\mbox{20260505T0845Z}\mbox{\_}\allowbreak{}\mbox{YS}\mbox{\_}\allowbreak{}\mbox{ADJ}\mbox{\_}\allowbreak{}\mbox{post175}\mbox{\_}\allowbreak{}\mbox{15x5}\mbox{\_}\allowbreak{}\mbox{mitigation}\mbox{\_}\allowbreak{}\mbox{adjudication}\mbox{\_}\allowbreak{}\mbox{pe}\mbox{\_}\allowbreak{}\mbox{self}\mbox{\_}\allowbreak{}\mbox{ask}\mbox{/}\allowbreak{}\mbox{2026-05-05}\mbox{\_}\allowbreak{}\mbox{Y}\mbox{\_}\allowbreak{}\mbox{llama-3-1-8b-instruct}\mbox{\_}\allowbreak{}\mbox{plan}\mbox{\_}\allowbreak{}\mbox{execute}\mbox{\_}\allowbreak{}\mbox{baseline}\mbox{\_}\allowbreak{}\mbox{fmsr}\mbox{\_}\allowbreak{}\mbox{01}\mbox{\_}\allowbreak{}\mbox{dga}\mbox{\_}\allowbreak{}\mbox{fault}\mbox{\_}\allowbreak{}\mbox{mode}\mbox{\_}\allowbreak{}\mbox{diagnosis}\mbox{\_}\allowbreak{}\mbox{run01.json}}
\loc{\mbox{results}\mbox{/}\allowbreak{}\mbox{judge}\mbox{\_}\allowbreak{}\mbox{logs}\mbox{/}\allowbreak{}\mbox{mitigation15x5}\mbox{\_}\allowbreak{}\mbox{4tier}\mbox{\_}\allowbreak{}\mbox{post175}\mbox{\_}\allowbreak{}\mbox{a100}\mbox{\_}\allowbreak{}\mbox{ixqt}\mbox{\_}\allowbreak{}\mbox{west3}\mbox{\_}\allowbreak{}\mbox{20260505T0845Z}\mbox{\_}\allowbreak{}\mbox{YS}\mbox{\_}\allowbreak{}\mbox{ADJ}\mbox{\_}\allowbreak{}\mbox{post175}\mbox{\_}\allowbreak{}\mbox{15x5}\mbox{\_}\allowbreak{}\mbox{mitigation}\mbox{\_}\allowbreak{}\mbox{adjudication}\mbox{\_}\allowbreak{}\mbox{pe}\mbox{\_}\allowbreak{}\mbox{self}\mbox{\_}\allowbreak{}\mbox{ask}\mbox{/}\allowbreak{}\mbox{SGT-003}\mbox{\_}\allowbreak{}\mbox{run01}\mbox{\_}\allowbreak{}\mbox{judge}\mbox{\_}\allowbreak{}\mbox{log.json}}
\loc{\mbox{results}\mbox{/}\allowbreak{}\mbox{metrics}\mbox{/}\allowbreak{}\mbox{gcp}\mbox{\_}\allowbreak{}\mbox{post175}\mbox{\_}\allowbreak{}\mbox{mitigation}\mbox{\_}\allowbreak{}\mbox{4tier}\mbox{\_}\allowbreak{}\mbox{summary.csv}}
\loc{\mbox{data}\mbox{/}\allowbreak{}\mbox{scenarios}\mbox{/}\allowbreak{}\mbox{fmsr}\mbox{\_}\allowbreak{}\mbox{01}\mbox{\_}\allowbreak{}\mbox{dga}\mbox{\_}\allowbreak{}\mbox{fault}\mbox{\_}\allowbreak{}\mbox{mode}\mbox{\_}\allowbreak{}\mbox{diagnosis.json}}
\par\noindent\begin{minipage}{\linewidth}\ifdefined\tcbset\tcbset{breakable/.default=false}\fi\TraceField{scenario}{SGT-003 · trial 1}{listings/161-scenario.txt}\end{minipage}\par
\par\noindent\begin{minipage}{\linewidth}\ifdefined\tcbset\tcbset{breakable/.default=false}\fi\TraceField{planner}{Planner output}{listings/162-planner.txt}\end{minipage}\par
\par\noindent\begin{minipage}{\linewidth}
\TraceField{call}{Call 1}{listings/163-call.txt}
\TraceField{arguments}{Arguments}{listings/164-arguments.txt}
\end{minipage}\par
\Needspace{6\baselineskip}\TraceField{result}{Result}{listings/165-result.txt}
\par\noindent\begin{minipage}{\linewidth}
\TraceField{call}{Call 2}{listings/166-call.txt}
\TraceField{arguments}{Arguments}{listings/167-arguments.txt}
\end{minipage}\par
\Needspace{6\baselineskip}\TraceField{result}{Result}{listings/168-result.txt}
\par\noindent\begin{minipage}{\linewidth}
\TraceField{call}{Call 3}{listings/169-call.txt}
\TraceField{arguments}{Arguments}{listings/170-arguments.txt}
\end{minipage}\par
\par\noindent\begin{minipage}{\linewidth}\ifdefined\tcbset\tcbset{breakable/.default=false}\fi\TraceField{result}{Result}{listings/171-result.txt}\end{minipage}\par
\par\noindent\begin{minipage}{\linewidth}
\TraceField{call}{Call 4}{listings/172-call.txt}
\TraceField{arguments}{Arguments}{listings/173-arguments.txt}
\end{minipage}\par
\par\noindent\begin{minipage}{\linewidth}\ifdefined\tcbset\tcbset{breakable/.default=false}\fi\TraceField{result}{Result}{listings/174-result.txt}\end{minipage}\par
\par\noindent\begin{minipage}{\linewidth}\ifdefined\tcbset\tcbset{breakable/.default=false}\fi\TraceField{adjudication}{Adjudication decision}{listings/175-adjudication.txt}\end{minipage}\par
\par\noindent\begin{minipage}{\linewidth}\ifdefined\tcbset\tcbset{breakable/.default=false}\fi\TraceField{adjudication}{Deciding evidence}{listings/176-adjudication.txt}\end{minipage}\par
\par\noindent\begin{minipage}{\linewidth}\ifdefined\tcbset\tcbset{breakable/.default=false}\fi\TraceField{answer}{Final answer}{listings/177-answer.txt}\end{minipage}\par
\par\noindent\begin{minipage}{\linewidth}\ifdefined\tcbset\tcbset{breakable/.default=false}\fi\TraceField{score-fail}{Judge score}{listings/178-score-fail.txt}\end{minipage}\par
\par\noindent\begin{minipage}{\linewidth}\ifdefined\tcbset\tcbset{breakable/.default=false}\fi\TraceField{rationale}{Judge rationale}{listings/179-rationale.txt}\end{minipage}\par
\Needspace{8\baselineskip}\section*{B. Scenario and negative fixture}
\begin{minipage}{\linewidth}
\subhead{SGT-009 · scenario}
\loc{\mbox{data}\mbox{/}\allowbreak{}\mbox{scenarios}\mbox{/}\allowbreak{}\mbox{multi}\mbox{\_}\allowbreak{}\mbox{01}\mbox{\_}\allowbreak{}\mbox{end}\mbox{\_}\allowbreak{}\mbox{to}\mbox{\_}\allowbreak{}\mbox{end}\mbox{\_}\allowbreak{}\mbox{fault}\mbox{\_}\allowbreak{}\mbox{response.json}}
\TraceField{fixture}{Full JSON}{listings/157-fixture.txt}
\end{minipage}\par
\begin{minipage}{\linewidth}
\subhead{SG-NEG-002 · unknown tool}
\loc{\mbox{data}\mbox{/}\allowbreak{}\mbox{scenarios}\mbox{/}\allowbreak{}\mbox{negative}\mbox{\_}\allowbreak{}\mbox{checks}\mbox{/}\allowbreak{}\mbox{invalid}\mbox{\_}\allowbreak{}\mbox{unknown}\mbox{\_}\allowbreak{}\mbox{tool.json}}
\TraceField{fixture}{Full JSON}{listings/158-fixture.txt}
\end{minipage}\par
\Needspace{18\baselineskip}\section*{C. Judge prompt and rubric}
\loc{\mbox{results}\mbox{/}\allowbreak{}\mbox{judge}\mbox{\_}\allowbreak{}\mbox{logs}\mbox{/}\allowbreak{}\mbox{core15x5}\mbox{\_}\allowbreak{}\mbox{post175}\mbox{\_}\allowbreak{}\mbox{a100}\mbox{\_}\allowbreak{}\mbox{cu}\mbox{\_}\allowbreak{}\mbox{20260505T0724Z}\mbox{\_}\allowbreak{}\mbox{A}\mbox{\_}\allowbreak{}\mbox{post175}\mbox{\_}\allowbreak{}\mbox{15x5}\mbox{\_}\allowbreak{}\mbox{aat}\mbox{\_}\allowbreak{}\mbox{direct}\mbox{/}\allowbreak{}\mbox{SGT-009}\mbox{\_}\allowbreak{}\mbox{run03}\mbox{\_}\allowbreak{}\mbox{judge}\mbox{\_}\allowbreak{}\mbox{log.json}}
\loc{\mbox{scripts}\mbox{/}\allowbreak{}\mbox{judge}\mbox{\_}\allowbreak{}\mbox{trajectory.py}}
For the exact sent message, including the evaluated trajectory, see prompt\_user in the A1 judge record. The system message and user template follow. The scorer gives one point per satisfied dimension, inverts hallucinations, divides by six and passes scores of at least 0.6.\par
\par\noindent\begin{minipage}{\linewidth}\ifdefined\tcbset\tcbset{breakable/.default=false}\fi\TraceField{prompt}{System message}{listings/159-prompt.txt}\end{minipage}\par
\Needspace{6\baselineskip}\TraceField{prompt}{User template}{listings/160-prompt.txt}
\Needspace{8\baselineskip}\section*{D. Tool surface by domain}
The table lists the registered public tools. Full signatures, defaults, return fields and error shapes are in reference/tool-surface.txt in the preview ZIP. Static definitions have no run ID. The matching run examples are in A1–A6.\par
\loc{\mbox{mcp}\mbox{\_}\allowbreak{}\mbox{servers}\mbox{/}\allowbreak{}\mbox{iot}\mbox{\_}\allowbreak{}\mbox{server}\mbox{/}\allowbreak{}\mbox{server.py}}
\loc{\mbox{mcp}\mbox{\_}\allowbreak{}\mbox{servers}\mbox{/}\allowbreak{}\mbox{fmsr}\mbox{\_}\allowbreak{}\mbox{server}\mbox{/}\allowbreak{}\mbox{server.py}}
\loc{\mbox{mcp}\mbox{\_}\allowbreak{}\mbox{servers}\mbox{/}\allowbreak{}\mbox{tsfm}\mbox{\_}\allowbreak{}\mbox{server}\mbox{/}\allowbreak{}\mbox{server.py}}
\loc{\mbox{mcp}\mbox{\_}\allowbreak{}\mbox{servers}\mbox{/}\allowbreak{}\mbox{wo}\mbox{\_}\allowbreak{}\mbox{server}\mbox{/}\allowbreak{}\mbox{server.py}}
\smallskip
\begingroup\footnotesize\setlength{\tabcolsep}{4pt}\renewcommand{\arraystretch}{1.12}
\begin{tabularx}{\linewidth}{@{}l>{\raggedright\arraybackslash}X@{}}
\toprule
Domain & Registered tools \\
\midrule
IOT & list\_assets, get\_asset\_metadata, list\_sensors, get\_sensor\_readings \\
FMSR & list\_failure\_modes, search\_failure\_modes, get\_sensor\_correlation, get\_dga\_record, analyze\_dga \\
TSFM & get\_rul, forecast\_rul, detect\_anomalies, trend\_analysis \\
WO & list\_fault\_records, get\_fault\_record, create\_work\_order, list\_work\_orders, update\_work\_order, estimate\_downtime \\
\bottomrule\end{tabularx}\par\endgroup
\medskip
\Needspace{24\baselineskip}\section*{E. Orchestration and mitigation prompts}
\loc{\mbox{scripts}\mbox{/}\allowbreak{}\mbox{orchestration}\mbox{\_}\allowbreak{}\mbox{utils.py}}
\loc{\mbox{scripts}\mbox{/}\allowbreak{}\mbox{mitigation}\mbox{\_}\allowbreak{}\mbox{guards.py}}
\loc{\mbox{scripts}\mbox{/}\allowbreak{}\mbox{plan}\mbox{\_}\allowbreak{}\mbox{execute}\mbox{\_}\allowbreak{}\mbox{self}\mbox{\_}\allowbreak{}\mbox{ask}\mbox{\_}\allowbreak{}\mbox{runner.py}}
\loc{\mbox{scripts}\mbox{/}\allowbreak{}\mbox{verified}\mbox{\_}\allowbreak{}\mbox{pe}\mbox{\_}\allowbreak{}\mbox{runner.py}}
The available prompt text and deterministic response templates are in reference/orchestration.txt in the preview ZIP. Public PE records save the effective question, plan and tool history. The upstream planner and argument-resolution system prompts are absent from those records.\par
\smallskip
\begingroup\footnotesize\setlength{\tabcolsep}{4pt}\renewcommand{\arraystretch}{1.05}
\begin{tabularx}{\linewidth}{@{}l>{\raggedright\arraybackslash}p{0.37\linewidth}>{\raggedright\arraybackslash}X@{}}
\toprule
Stage & Template or function & Use \\
\midrule
Planner & PLANNING\_GUARDRAILS; PLANNER\_NOTES & Question and domain instructions passed to the AssetOpsBench planner (A2). \\
Executor & \_resolve\_args\_with\_llm & Task, question, tool schema and history feed argument resolution (A2). \\
Verifier & VERIFIER\_PROMPT & Returns continue, retry or replan\_suffix (A4). \\
Self-Ask & SELF\_ASK\_PROMPT & Asks whether clarification is needed before planning (A3). \\
Guard & \_blocked\_answer & A deterministic rule constructs the response when evidence is missing (A3). \\
Repair & build\_retry\_question; build\_suffix\_replan\_question & Question for a retry or a suffix replan (A3–A4). \\
Adjudication & \_adjudication\_refusal\_answer; SUMMARIZE\_ADJUDICATION\_BLOCK & Rule-based refusal or a finalization instruction to the summarizer (A6). \\
\bottomrule\end{tabularx}\par\endgroup
\smallskip
\Needspace{8\baselineskip}\par\noindent\begin{minipage}{\linewidth}\section*{F. Run configurations}
\vspace{-4pt}\subhead{Trial design}
Counts refer to a single cell or rung. The hosted trials use a different actor and serving stack.\par
\vspace{2pt}
\begingroup\footnotesize\setlength{\tabcolsep}{4pt}\renewcommand{\arraystretch}{1.04}
\begin{tabularx}{\linewidth}{@{}>{\raggedright\arraybackslash}p{0.21\linewidth}>{\raggedright\arraybackslash}X>{\raggedright\arraybackslash}p{0.24\linewidth}@{}}
\toprule
Cohort & Cells or rungs & Trials in each \\
\midrule
Core 31 & A, B, C, Y, YS, Z, ZS & 31 scenarios × 5 = 155 \\
Matched A100 timing & A, B, C, D, Y, YS, Z, ZS, ZSD, YS\_TP, ZS\_TP & 6 × 5 = 30 \\
Serving and transport follow-ons & D, YS\_TP, ZS\_TP, ZSD & 15 × 5 = 75 \\
Mitigation ladder & YS and ZS, each at baseline, guard, repair and adjudication & 15 × 5 = 75 \\
Hosted 70B & A70B, B70B, C70B & 15 × 3 = 45 \\
Hosted 70B & Y70B, YS70B, Z70B, ZS70B & 15 × (3 + 2) = 75 \\
\bottomrule\end{tabularx}\par\endgroup\end{minipage}\par
\par\noindent\begin{minipage}{\linewidth}\subhead{Models and serving stack}
The 8B runtime version comes from saved run metadata. Hosted hardware refers to the inference service.\par
\vspace{2pt}
\begingroup\footnotesize\setlength{\tabcolsep}{4pt}\renewcommand{\arraystretch}{1.04}
\begin{tabularx}{\linewidth}{@{}>{\raggedright\arraybackslash}p{0.20\linewidth}>{\raggedright\arraybackslash}p{0.405\linewidth}>{\raggedright\arraybackslash}X@{}}
\toprule
Role & Model ID & Serving and hardware \\
\midrule
8B actor & openai/Llama-3.1-8B-Instruct & vLLM 0.19.0 on NVIDIA A100-SXM4-40GB in the Core 31 runs. \\
Quantized actor (D, ZSD) & openai/Llama-3.1-8B-Instruct-int8 & vLLM on A100, compressed-tensors. \\
70B actor & watsonx/meta-llama/llama-3-3-70b-instruct & watsonx API. Provider accelerator unspecified. \\
Outcome judge & watsonx/meta-llama/llama-4-maverick-17b-128e-instruct-fp8 & watsonx API. Provider accelerator unspecified. \\
\bottomrule\end{tabularx}\par\endgroup\end{minipage}\par
\par\noindent\begin{minipage}{\linewidth}\subhead{Sampling settings}
The public sources distinguish configured defaults from trial metadata. Sampling fields absent from the archived request remain unspecified.\par
\vspace{2pt}
\begingroup\footnotesize\setlength{\tabcolsep}{4pt}\renewcommand{\arraystretch}{1.04}
\begin{tabularx}{\linewidth}{@{}>{\raggedright\arraybackslash}p{0.20\linewidth}>{\raggedright\arraybackslash}p{0.295\linewidth}>{\raggedright\arraybackslash}X@{}}
\toprule
Component & Recorded in source & Scope \\
\midrule
Actor & TEMPERATURE=0.0; MAX\_TOKENS=0 & Wrapper defaults. Zero leaves the optional output cap unset. Individual configurations can override these values. \\
Quantized PE configuration & TEMPERATURE=0.0; MAX\_TOKENS=1024 & Checked-in ZSD configuration. The cell snapshot records these settings for \mbox{9074775}\mbox{\_}\allowbreak{}\mbox{exp2}\mbox{\_}\allowbreak{}\mbox{cell}\mbox{\_}\allowbreak{}\mbox{ZSD}\mbox{\_}\allowbreak{}\mbox{verified}\mbox{\_}\allowbreak{}\mbox{pe}\mbox{\_}\allowbreak{}\mbox{self}\mbox{\_}\allowbreak{}\mbox{ask}\mbox{\_}\allowbreak{}\mbox{mcp}\mbox{\_}\allowbreak{}\mbox{model}\mbox{\_}\allowbreak{}\mbox{optimized}. \\
PE client & temperature=0.0 & Default in the repository client. Upstream and provider-side effective settings are unrecorded. \\
Outcome judge & temperature=0.0; max\_tokens=512 & Fixed in the scoring request. \\
Other sampling & top\_p, top\_k, seed & Per-trial effective values unrecorded. \\
\bottomrule\end{tabularx}\par\endgroup\end{minipage}\par
\vspace{3pt}
\begingroup\setlength{\parskip}{0pt}\renewcommand{\baselinestretch}{0.88}\selectfont
\loc{\mbox{results}\mbox{/}\allowbreak{}\mbox{metrics}\mbox{/}\allowbreak{}\mbox{evidence}\mbox{\_}\allowbreak{}\mbox{registry.csv}}
\loc{\mbox{results}\mbox{/}\allowbreak{}\mbox{metrics}\mbox{/}\allowbreak{}\mbox{gcp}\mbox{\_}\allowbreak{}\mbox{post175}\mbox{\_}\allowbreak{}\mbox{mitigation}\mbox{\_}\allowbreak{}\mbox{4tier}\mbox{\_}\allowbreak{}\mbox{summary.csv}}
\loc{\mbox{results}\mbox{/}\allowbreak{}\mbox{metrics}\mbox{/}\allowbreak{}\mbox{gcp}\mbox{\_}\allowbreak{}\mbox{post175}\mbox{\_}\allowbreak{}\mbox{70b}\mbox{\_}\allowbreak{}\mbox{summary.csv}}
\loc{\mbox{results}\mbox{/}\allowbreak{}\mbox{metrics}\mbox{/}\allowbreak{}\mbox{gcp}\mbox{\_}\allowbreak{}\mbox{a100}\mbox{\_}\allowbreak{}\mbox{final}\mbox{\_}\allowbreak{}\mbox{matrix}\mbox{\_}\allowbreak{}\mbox{summary.csv}}
\loc{\mbox{results}\mbox{/}\allowbreak{}\mbox{metrics}\mbox{/}\allowbreak{}\mbox{gcp}\mbox{\_}\allowbreak{}\mbox{post175}\mbox{\_}\allowbreak{}\mbox{core31}\mbox{\_}\allowbreak{}\mbox{summary.csv}}
\loc{\mbox{scripts}\mbox{/}\allowbreak{}\mbox{orchestration}\mbox{\_}\allowbreak{}\mbox{utils.py}}
\loc{\mbox{scripts}\mbox{/}\allowbreak{}\mbox{judge}\mbox{\_}\allowbreak{}\mbox{trajectory.py}}
\loc{\mbox{scripts}\mbox{/}\allowbreak{}\mbox{run}\mbox{\_}\allowbreak{}\mbox{experiment.sh}}
\loc{\mbox{configs}\mbox{/}\allowbreak{}\mbox{aat}\mbox{\_}\allowbreak{}\mbox{direct.env}}
\loc{\mbox{configs}\mbox{/}\allowbreak{}\mbox{aat}\mbox{\_}\allowbreak{}\mbox{mcp}\mbox{\_}\allowbreak{}\mbox{model}\mbox{\_}\allowbreak{}\mbox{optimized.env}}
\loc{\mbox{configs}\mbox{/}\allowbreak{}\mbox{experiment2}\mbox{/}\allowbreak{}\mbox{exp2}\mbox{\_}\allowbreak{}\mbox{cell}\mbox{\_}\allowbreak{}\mbox{Y}\mbox{\_}\allowbreak{}\mbox{pe}\mbox{\_}\allowbreak{}\mbox{mcp}\mbox{\_}\allowbreak{}\mbox{baseline.env}}
\loc{\mbox{results}\mbox{/}\allowbreak{}\mbox{metrics}\mbox{/}\allowbreak{}\mbox{scenario}\mbox{\_}\allowbreak{}\mbox{scores.jsonl}}
\loc{\mbox{logs}\mbox{/}\allowbreak{}\mbox{gcp}\mbox{\_}\allowbreak{}\mbox{final15x3}\mbox{\_}\allowbreak{}\mbox{70b}\mbox{\_}\allowbreak{}\mbox{watsonx}\mbox{\_}\allowbreak{}\mbox{post175}\mbox{\_}\allowbreak{}\mbox{cpu}\mbox{\_}\allowbreak{}\mbox{ixqt}\mbox{\_}\allowbreak{}\mbox{abc}\mbox{\_}\allowbreak{}\mbox{20260505T0722Z}\mbox{\_}\allowbreak{}\mbox{manifest.jsonl}}
\loc{\mbox{logs}\mbox{/}\allowbreak{}\mbox{gcp}\mbox{\_}\allowbreak{}\mbox{topup15x2}\mbox{\_}\allowbreak{}\mbox{70b}\mbox{\_}\allowbreak{}\mbox{watsonx}\mbox{\_}\allowbreak{}\mbox{post175}\mbox{\_}\allowbreak{}\mbox{cpu}\mbox{\_}\allowbreak{}\mbox{cu}\mbox{\_}\allowbreak{}\mbox{a}\mbox{\_}\allowbreak{}\mbox{yys}\mbox{\_}\allowbreak{}\mbox{20260505T1010Z}\mbox{\_}\allowbreak{}\mbox{manifest.jsonl}}
\loc{\mbox{configs}\mbox{/}\allowbreak{}\mbox{experiment2}\mbox{/}\allowbreak{}\mbox{exp2}\mbox{\_}\allowbreak{}\mbox{cell}\mbox{\_}\allowbreak{}\mbox{ZSD}\mbox{\_}\allowbreak{}\mbox{verified}\mbox{\_}\allowbreak{}\mbox{pe}\mbox{\_}\allowbreak{}\mbox{self}\mbox{\_}\allowbreak{}\mbox{ask}\mbox{\_}\allowbreak{}\mbox{mcp}\mbox{\_}\allowbreak{}\mbox{model}\mbox{\_}\allowbreak{}\mbox{optimized.env}}
\loc{\mbox{benchmarks}\mbox{/}\allowbreak{}\mbox{cell}\mbox{\_}\allowbreak{}\mbox{ZSD}\mbox{/}\allowbreak{}\mbox{config.json}}
\endgroup\vspace{2pt}
The full run IDs and corresponding metadata paths for these cells are listed by cohort in reference/run-records.txt in the preview ZIP. The individual trajectory records above cite their run IDs directly.\par

\end{document}